\pdfoutput=1
\ifdefined\pdfsuppressptexinfo \pdfsuppressptexinfo=-1 \fi
\documentclass[acmsmall,screen,nonacm]{acmart}
\setcopyright{none}
\AtBeginDocument{}

\usepackage{booktabs}
\usepackage{multirow}
\usepackage{siunitx}
\usepackage{subcaption}
\usepackage{xcolor}
\usepackage{algorithm}
\usepackage{algpseudocode}
\usepackage{graphicx}
\usepackage{tikz}
\usepackage{placeins}
\usetikzlibrary{arrows.meta,positioning,fit,calc,backgrounds,shapes.geometric}

\newcommand{\R}{\mathbb{R}}
\newcommand{\figref}[1]{Figure~\ref{#1}}
\newcommand{\tabref}[1]{Table~\ref{#1}}
\newcommand{\secref}[1]{Section~\ref{#1}}
\newcommand{\appref}[1]{Appendix~\ref{#1}}
\newcommand{\eqnref}[1]{Equation~(\ref{#1})}
\newcolumntype{I}{!{\textcolor{black!30}{\vrule width 0.4pt}}}
\newcommand{\tablerules}{\setlength{\aboverulesep}{0pt}\setlength{\belowrulesep}{0pt}%
  \renewcommand{\arraystretch}{1.2}}
\newcommand{\grp}[1]{\ensuremath{G_{#1}}} %

\newcommand{\zel}{z}                       %
\newcommand{\zn}{\tilde{z}}                %
\newcommand{\pos}{\mathbf{x}}              %
\newcommand{\Grid}{\Omega}                 %
\newcommand{\loc}{\mathbf{u}}              %
\newcommand{\valid}{m}                     %
\newcommand{\off}{o}                       %
\newcommand{\rng}{R}                       %
\newcommand{\rtok}{\mathbf{r}}             %
\newcommand{\ptok}{\mathbf{p}}             %
\newcommand{\Regions}{\mathcal{K}}         %
\newcommand{\Patches}{\mathcal{J}}         %
\newcommand{\Live}{\mathcal{A}}            %
\newcommand{\Kept}{\mathcal{J}_{m}}       %
\newcommand{\Enc}[1]{E_{\mathrm{#1}}}      %
\newcommand{\Gen}[1]{M_{\mathrm{#1}}}      %
\newcommand{\Siren}[1]{\Phi_{\mathrm{#1}}} %
\newcommand{\rfield}{v}                    %
\newcommand{\win}{w}                       %
\newcommand{\cf}{s}                        %
\newcommand{\rf}{g}                        %
\newcommand{\full}{f}                      %
\newcommand{\target}{t}                    %
\newcommand{\Smooth}{\mathcal{S}}          %
\newcommand{\Quant}{Q}                     %
\newcommand{\stepr}{\Delta_{\mathrm{r}}}   %
\newcommand{\stepp}{\Delta_{\mathrm{p}}}   %
\newcommand{\mult}{\mu}                    %
\newcommand{\ratew}{\beta}                 %
\newcommand{\Loss}{\mathcal{L}}
\newcommand{\gradw}{\lambda_{\mathrm{grad}}}  %
\newcommand{\sg}{\operatorname{sg}}        %

\begin{document}

\title{Amortized Two-Level Implicit Neural Representations for Terrain Storage and Analysis}

\author{Haoan Feng}
\affiliation{%
  \institution{University of Maryland}
  \city{College Park}
  \state{Maryland}
  \country{USA}}
\email{hfengac@umd.edu}

\author{Xin Xu}
\affiliation{%
  \institution{University of Maryland}
  \city{College Park}
  \state{Maryland}
  \country{USA}}
\email{xinxu629@umd.edu}

\author{Leila De Floriani}
\affiliation{%
  \institution{University of Maryland}
  \city{College Park}
  \state{Maryland}
  \country{USA}}
\email{deflo@umd.edu}

\renewcommand{\shortauthors}{Feng et al.}

\begin{abstract}
Gridded digital elevation models (DEMs) are distributed as tiles, which are
stored and transmitted as files and analyzed, for instance for slope and
critical points, on a surface smoothed to a coarser scale. Implicit neural
representations (INRs) represent a tile by a continuous surface with analytic
derivatives, and amortized INRs obtain this surface for a new tile
from a shared network, in a single forward pass or a few gradient steps,
instead of fitting a network to each tile. As
we show in this paper, however, the best amortized INRs are not consistently
more accurate than a raster codec once their latents are written into
entropy-coded files. Their files also lack a separately decodable part, so that
even an analysis at a coarse scale must read and decode the whole file and then
smooth the result. We propose an amortized two-level INR, in which a feed-forward
pass of a shared model converts a tile into a smoothed shape field with analytic derivatives and
a geometry field that restores the remaining detail, more than two orders of
magnitude faster than fitting a network to the tile to the same accuracy. Both
fields are entropy-coded into one file whose first part can be decoded
separately into the shape field. On a DEM dataset curated from 13 public
sources of various ground sampling distances, our files are more accurate than
those of the raster codecs SZ3 and LERC and of prior amortized INRs of the same
size, from 2.8 to 6.5\,KB per tile, with a peak signal-to-noise ratio
3.5--6.0\,dB above that of SZ3. A topological terrain analysis shows that the
shape field decoded from the first part alone recovers the significant critical
points of the smoothed tile with an F1 score of 0.96, and the shape fields of
adjoining tiles can be decoded jointly into one surface that is continuous
across tile boundaries.

\end{abstract}

\begin{CCSXML}
<ccs2012>
 <concept>
  <concept_id>10002951.10003227.10003236</concept_id>
  <concept_desc>Information systems~Spatial-temporal systems</concept_desc>
  <concept_significance>500</concept_significance>
 </concept>
 <concept>
  <concept_id>10010147.10010257.10010293.10010294</concept_id>
  <concept_desc>Computing methodologies~Neural networks</concept_desc>
  <concept_significance>500</concept_significance>
 </concept>
 <concept>
  <concept_id>10010147.10010371.10010396</concept_id>
  <concept_desc>Computing methodologies~Shape modeling</concept_desc>
  <concept_significance>300</concept_significance>
 </concept>
</ccs2012>
\end{CCSXML}
\ccsdesc[500]{Information systems~Spatial-temporal systems}
\ccsdesc[500]{Computing methodologies~Neural networks}
\ccsdesc[300]{Computing methodologies~Shape modeling}

\keywords{Implicit neural representations, digital elevation models, amortized inference, terrain analysis, compression}

\maketitle

\section{Introduction}
\label{sec:introduction}

Digital elevation models (DEMs) represent the elevation of the terrain surface,
most commonly as elevations sampled on a regular grid, and also as triangulated
irregular networks or contours~\cite{li2004digital}. This paper concerns gridded
DEMs, whose ground sampling distance (GSD), the distance on the ground between
neighboring samples, ranges from half a meter to hundreds of meters. For
example, national terrain models such as swissALTI3D~\cite{swissALTI3D} and the
USGS 3DEP 1\,m DEM~\cite{usgs3dep} are produced from airborne lidar and aerial
imagery at about one meter, and global DEMs such as
FABDEM~\cite{hawker2022fabdem} and GEBCO~\cite{gebco2026grid,mayer2018gebco} at
tens and hundreds of meters. Mapping agencies and data providers store and
distribute such DEMs as terrain tiles, each of which serves two purposes.
First, a tile is stored and transmitted as a file, whose size is traded against
the accuracy of its elevations. Second, it is analyzed to support downstream
applications such as cartography, hydrological modeling and land-use
management, for instance through its slope, aspect and critical points, i.e.,
its peaks, pits and saddles~\cite{wilson2000terrain,hengl2009geomorphometry}.
Such analysis often operates on the terrain smoothed by a Gaussian kernel,
which scale-space theory~\cite{lindeberg1994scalespace} regards as the terrain
at the scale of that kernel. The two purposes are usually served in sequence.
The file is first decoded to a full grid of elevations, from which the smoothed
terrain and its derivatives are then computed.

An implicit neural representation (INR) can serve both purposes with a single
object. It represents a tile by a neural terrain function, i.e., a coordinate
network that maps a position to an elevation. The tile is thus stored as the
weights of the network and can be queried at any position, not only at the
samples on which the network was trained. In a SIREN~\cite{sitzmann2020siren},
a coordinate network with sine activations, the derivative of the network is
itself a sine network, so that the network represents a surface together with
its slopes and curvatures. Training can therefore fit the gradient of the
surface in addition to its elevations, and every derivative is computed exactly
at any position by automatic differentiation.
ImplicitTerrain~\cite{feng2024implicitterrain} exploits this property with two
levels, a smoothed surface and the detail it leaves out. One SIREN fits a
Gaussian smoothing of the tile, whose analytic derivatives yield slope,
curvature and critical points, and a second SIREN fits the residual. Together
they reconstruct the tile more accurately than a single network of comparable
size. ImplicitTerrainV2~\cite{feng2026implicitterrainv2} further concentrates
the residual network on the most detailed parts of the tile and entropy-codes
both networks into a compact file. Both methods, however, obtain the networks
of a tile by a separate optimization, which is required for every tile of a DEM.

Amortization can reduce this cost. An amortized INR trains one shared network
once on many instances, so that a new instance requires no or only a few
optimization steps of its own. Each instance is represented by a small latent
vector that conditions the shared coordinate network. Hypernetwork-based
methods predict this latent in a single forward
pass~\cite{ha2017hypernetworks,chen2022transinr,gwilliam2026huvr}, whereas
meta-learning methods reach it in a few gradient steps from an initialization
learned across many
instances~\cite{finn2017maml,tancik2021learnedinit,dupont2022functa,bauer2023spatial}.
A whole DEM can thus be converted without a full optimization for any of its
tiles. These methods, however, were developed mainly for natural images. In our
earlier study~\cite{feng2026rethinking}, we benchmarked
TransINR~\cite{chen2022transinr}, Functa~\cite{dupont2022functa} and
HUVR~\cite{gwilliam2026huvr} on terrain at 1\,m GSD and adapted the most
accurate of them, HUVR, by replacing its ReLU coordinate network with a SIREN.
At an equal latent size in bytes, the resulting HUVR+SIREN improved the peak
signal-to-noise ratio (PSNR) of HUVR by 2.83\,dB.

A latent of a given size, however, is not yet a file. As we show in this paper,
once the latents are quantized and entropy-coded into files of equal size,
HUVR+SIREN and HUVR become nearly indistinguishable on a DEM dataset of various
GSDs, and neither is consistently more accurate than the error-bounded raster
codec SZ3~\cite{liang2022sz3}. Across the matched file sizes, both are
2.2--2.3\,dB less accurate than SZ3 at the smallest size and 0.6--1.4\,dB more
accurate at the larger ones. Moreover, their latents describe the tile at a
single level of detail. As with an SZ3 file, the whole file must therefore be
read and decoded, and the result smoothed, before any analysis at a coarse
scale. For the two purposes of a tile, amortized INRs thus offer fast
conversion, but neither a clear gain in storage nor a direct route to analysis.

\begin{figure}[t]
  \centering
  \includegraphics[width=\textwidth]{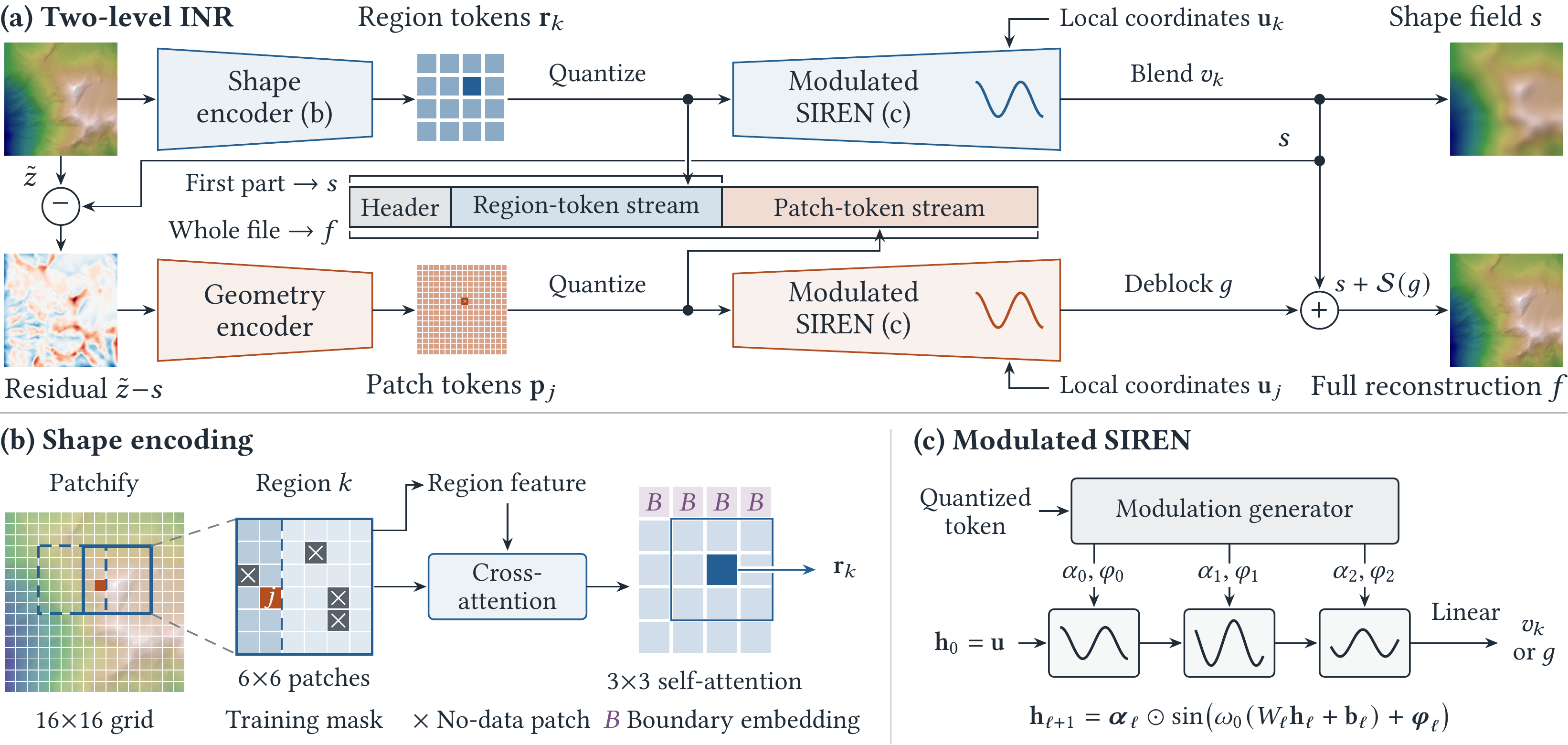}
  \caption{\textbf{Two-level neural terrain representation.}
  (a) The file holds two arithmetic-coded streams (schematic). Each patch token encodes one residual patch.
  (b) The mean embedding of the kept patches helps initialize the region feature. Both attention stages
  repeat in a second block. (c) Each branch has its own modulation generator and shared SIREN.
  USGS 3DEP tile courtesy of the U.S. Geological Survey.}
  \label{fig:overview}
  \Description{The first part of the file decodes to the shape field. The geometry encoder reads the residual
  against that field. Decoding the whole file adds the deblocked geometry field to the shape field.
  Each region attends to the kept patches it covers and then to neighboring regions.
  A learned boundary embedding stands in for missing neighbors. Each quantized token controls
  the amplitudes and phases of three sine layers queried at local coordinates.}
\end{figure}

We propose an amortized two-level INR that addresses both shortcomings by
carrying the two levels of ImplicitTerrain into the amortized setting, as shown
in \figref{fig:overview}. A single forward pass of a shared model converts a
tile into a shape field, i.e., a smoothed surface with analytic derivatives,
and a geometry field that restores the detail the shape field leaves out. The
two fields are described by latent vectors, namely region tokens for 16
overlapping regions of the tile and patch tokens for its small patches. Since a
patch token encodes only the residual between the tile and the shape field, its
bytes are spent on the detail that the shape field misses. Both kinds of tokens
are entropy-coded into one file with the region tokens first, a layout we call
the neural terrain format. The first part of the file can thus be decoded
separately into the shape field for analysis, whereas the whole file decodes to
the full reconstruction of the tile. Feed-forward conversion is more than two orders of
magnitude faster than fitting a network to each tile to the same accuracy.

Real DEMs pose two further problems beyond those of a single complete tile.
First, elevation sources contain no-data areas at the edges of surveys and
wherever a source has gaps. Because the geometry field is stored patch by
patch, a patch that lies entirely in such an area stores no token, and masked
training teaches the encoders to represent the rest of the tile as they would in
a complete tile, without filling the gap. In our experiments, the remaining
patches lose at most 0.21\,dB of PSNR when up to half of the patches of a tile
are missing. Second, slope and critical-point analysis often extends over areas
larger than one tile, where tiles converted independently do not match along
their boundaries. Because the regions overlap and continue across tile
boundaries, the shape fields of adjoining tiles, each converted on its own, can
be decoded jointly into one continuous surface. Near tile boundaries, joint
decoding reduces the elevation RMSE of the shape field by about 70\% relative
to independent decoding.

To evaluate the method, we curate a DEM dataset from 13 public sources of
various GSDs and compare our method with TransINR, Functa, HUVR and HUVR+SIREN
as well as with the raster codecs SZ3 and LERC~\cite{esri2021lerc}. At three
matched file sizes, our full reconstruction achieves the highest PSNR among all
methods that reach these sizes, in every GSD group. Averaged over the groups, it
lies 3.5--6.0\,dB above SZ3 and 2.1--6.9\,dB above HUVR across the three sizes.
To test whether the shape field alone supports analysis, we perform a
topological terrain analysis on it. Decoded from the first 11--25\% of a file,
the shape field recovers the significant peaks, pits and saddles of the
smoothed tile with an F1 score of 0.96. At the same number of bytes, a coarser
copy of the tile and an SZ3 file, each smoothed after decoding, reach only 0.89
and 0.58.

Our contributions are threefold:
\begin{itemize}
  \item An amortized two-level INR for terrain, in which a shared model
  converts a tile without per-tile optimization into a smoothed shape field with
  analytic derivatives and a geometry field that encodes only the residual. Its
  regions continue across tile boundaries, so that the shape fields of adjoining
  tiles can be decoded jointly into one surface, and masked training makes it
  robust to no-data areas.
  \item A file format for tile collections, the neural terrain format, whose
  first part serves analysis on its own and which skips no-data patches without
  filling them.
  \item An evaluation on a DEM dataset of various GSDs that codes prior
  amortized INRs into files, compares them and our method with raster codecs at
  matched file sizes, and tests the shape field by topological terrain
  analysis.
\end{itemize}

\section{Related work}
\label{sec:related-work}

\paragraph{Terrain rasters and their coding.}
A DEM represents the terrain surface as a raster, a regular grid of elevations
at one GSD~\cite{li2004digital}, and is distributed as tiles, typically in
GeoTIFF files such as Cloud Optimized GeoTIFFs~\cite{ogc2023cog}. A DEM of fine
GSD that covers a country holds billions of samples, so the tiles are
compressed for storage and transmission. Elevation grids have been compressed
without loss by Huffman coding~\cite{kidner1992huffman} and wavelet
coding~\cite{boucheron2005waveletdem}, with a bounded error per
sample~\cite{panchagnula2004nearlossless}, and with general image codecs such as
JPEG~2000~\cite{ruzicka2015jpeg2000dem}. Compressors for floating-point
scientific data are also applied to elevations. ZFP~\cite{lindstrom2014zfp}
codes an array either at a fixed number of bits per value or within an error
bound, and SZ3~\cite{liang2022sz3}
keeps the error of every sample within a bound set by the user.
LERC~\cite{esri2021lerc}, designed for rasters such as DEMs, also bounds the
error per sample and stores a mask of the valid samples, so no-data areas need
no fill value. Our format likewise stores nothing for no-data patches.
Other lossy coders preserve properties that an analysis reads from the data.
\citet{xie2010slope} preserve the slope of the terrain, and for scalar fields in
general, \citet{soler2018topological} preserve persistence-based features and
TopoSZ~\cite{yan2024toposz} preserves the contour tree within the SZ
compressor. Of
these codecs, we compare our method with SZ3 and LERC, and report ZFP in the
appendix.

Analysis and display at a coarse scale are served either by coarser copies of a
raster, such as the overviews of a Cloud Optimized GeoTIFF~\cite{ogc2023cog}
and pyramids of tiles at a series of GSDs~\cite{ogc2022tms}, or by scalable
codecs that order one stream from coarse to fine. The Laplacian
pyramid~\cite{burt1983laplacian} stores a coarse image and the residuals
against its expansion, and a JPEG~2000 codestream~\cite{skodras2001jpeg2000}
decodes progressively to larger image sizes. In all of these, the coarse level
is a grid at a coarser GSD, and slope and curvature at the coarse scale are
finite differences~\cite{horn1981hill,zevenbergen1987quantitative} on that
grid. The neural terrain format we propose instead stores, in its first part,
the terrain smoothed by a Gaussian as a continuous surface with analytic
derivatives, and, as a Laplacian pyramid does, the residual against it in the
second part.

\paragraph{Implicit neural representations.}
An implicit neural representation, also called a neural
field~\cite{xie2022neural}, represents a signal by a coordinate network that
maps a position to the value of the signal at that position. Occupancy
networks~\cite{mescheder2019occupancy}, IM-NET~\cite{chen2019learning} and
DeepSDF~\cite{park2019deepsdf} introduced the idea for 3D shapes, and
NeRF~\cite{mildenhall2021nerf} for the radiance fields of scenes. A coordinate
network with ReLU activations fits fine detail poorly, which a Fourier feature
mapping of the input~\cite{tancik2020fourier} or the sine activations of
SIREN~\cite{sitzmann2020siren} overcome. Some INRs separate a signal into scales
within a network fitted to it. BACON~\cite{lindell2022bacon} is band-limited and
has outputs at several scales, MINER~\cite{saragadam2022miner} fits a Laplacian
pyramid of small local networks, each to the residual of the coarser one, and
residual multiplicative filter networks~\cite{shekarforoush2022rmfn} add
frequency bands layer by layer. Their scales are frequency bands or image
sizes, chosen to fit the signal accurately rather than to serve an analysis. For terrain,
ImplicitTerrain~\cite{feng2024implicitterrain} and
ImplicitTerrainV2~\cite{feng2026implicitterrainv2} instead separate a tile into
a Gaussian smoothing of it, on which slope and critical points can be
analyzed directly, and the residual. Our shape field and geometry field
keep this split. The multiscale and terrain INRs above, however, fit their
networks to each instance.

\paragraph{Amortized implicit neural representations.}
Amortized INRs replace per-instance optimization with a model shared across
instances. Hypernetworks predict the latent or the weights of an instance in one
forward pass. TransINR~\cite{chen2022transinr} maps image patches with a
transformer to the weights of a coordinate network, and
HUVR~\cite{gwilliam2026huvr} predicts one latent for each image patch.
Functa~\cite{dupont2022functa} instead reaches a modulation vector in a few
gradient steps from a meta-learned initialization, building on the latent
modulation of a SIREN by \citet{mehta2021modulated}. Spatial
Functa~\cite{bauer2023spatial} arranges the modulations on a spatial grid, and
LIFT~\cite{kazerouni2025lift} derives local, intermediate and global latents
with a hierarchical latent generator. For terrain,
CDEM~\cite{yao2024continuous} maps an elevation grid with an encoder to latents,
from which a decoder predicts the elevation at any position. It targets
super-resolution rather than storage. None of these methods separates a
smoothed version of an instance from the residual. ImplicitTerrain makes this
split with networks fitted to each tile, and our method makes it in the
amortized model. Its region tokens describe the shape field and can be decoded
without the patch tokens, which store the residual against it.

\paragraph{Neural codecs.}
Learned image codecs quantize the latents of an autoencoder and code them with
an entropy model, a learned probability model that sets the number of bits of
each value. \citet{balle2018hyperprior} condition the entropy model on a
hyperprior, side information coded with the latents, and
\citet{minnen2018joint} add a context model that predicts each latent from
those already decoded. INR codecs instead store a network or latents fitted to
each instance. COIN~\cite{dupont2021coin} quantizes the weights of an INR fitted
to one image, and \citet{strumpler2022inrcompression} add meta-learned
initializations and entropy coding. Cool-chic~\cite{ladune2023coolchic} and
C3~\cite{kim2024c3} overfit latents, a small decoder and an entropy model to
each image. COIN++~\cite{dupont2022coinpp} and VC-INR~\cite{schwarz2023vcinr}
are amortized. They entropy-code modulations obtained in a few gradient steps
from a meta-learned initialization. Neural codecs have also been applied to
geoscience data. \citet{huang2023climate} compress weather and climate data
with a coordinate network fitted to them, and \citet{mirowski2024atmospheric}
compress global atmospheric states with learned autoencoders. Like COIN++ and
VC-INR, our method is an amortized INR coded into files. It obtains the tokens
of a new tile in a single forward pass instead of gradient steps, so that a
whole DEM is converted quickly.

\section{Method}
\label{sec:method}

\subsection{Problem formulation}
\label{sec:method-overview}

A terrain tile is a grid of $256\times256$ elevation samples at a known GSD,
some of which may be no-data. We measure a position $\pos\in[0,256)^2$ from the
tile corner in units of the sample spacing, so that one unit corresponds to one
GSD on the ground and the sample centers form the set $\Grid$ of half-integer
positions. The tile is divided into 256 patches of $16\times16$ samples,
indexed by $j\in\Patches$. The elevations $\zel(\pos)$ are given in meters, and
the mask $\valid(\pos)\in\{0,1\}$ equals one at the valid samples, i.e., the
samples that are not no-data, which form the set $\Grid_{\valid}$. A patch whose
samples are all no-data is a no-data patch, and the remaining patches, which we
call kept patches, form the set $\Kept\subseteq\Patches$. Elevations are
normalized per tile over the valid samples,
\begin{equation}
  \off=\min_{\pos\in\Grid_{\valid}}\zel(\pos),\qquad
  \rng=\max_{\pos\in\Grid_{\valid}}\zel(\pos)-\off,\qquad
  \zn(\pos)=
  \begin{cases}
    2\,\big(\zel(\pos)-\off\big)/\rng-1, & \valid(\pos)=1,\\
    0, & \valid(\pos)=0,
  \end{cases}
  \label{eq:normalization}
\end{equation}
where $\rng$ is floored at $10^{-6}$\,m so that a flat tile normalizes to a
constant. The networks see only the normalized elevations. The offset $\off$
and the range $\rng$ are stored in the file, and a decoded field is mapped back
to meters by $\zel=\off+\tfrac{\rng}{2}(\zn+1)$. The GSD is stored as well. It
is not an input of any network and serves only to convert derivatives and
distances from sample spacings to meters.

ImplicitTerrain~\cite{feng2024implicitterrain} fits separate networks to each
tile, so that every tile requires its own optimization and stores its own
networks. We instead follow the amortized formulation of our earlier
study~\cite{feng2026rethinking}, in which an encoder $\Enc{}$ and a coordinate
network $\Siren{}$ are trained end to end, once, on many tiles. A new tile is
converted by a single forward pass of $\Enc{}$ into tokens, which $\Siren{}$
decodes into the function $\Siren{}(\cdot;\Enc{}(\zn))$ of the tile. Training
solves
\begin{equation}
  \min_{\Enc{},\,\Siren{}}\;\mathbb{E}_{\zn}\Big[\operatorname*{mean}_{\pos\in\Grid_{\valid}}
  \big(\Siren{}\big(\pos;\Enc{}(\zn)\big)-\zn(\pos)\big)^2\Big],
  \label{eq:amortized}
\end{equation}
where the expectation runs over the training tiles and the mean runs over the
valid samples $\Grid_{\valid}$, a notation we use for the mean over any set of
samples below. Only the tokens and a short header with metadata are stored for
each tile, whereas the trained networks are shared by all tiles as a
general-purpose converter of DEM tiles.

Our method instantiates \eqnref{eq:amortized} twice, as shown in
\figref{fig:overview}. A shape model represents the Gaussian-smoothed tile by a
shape field $\cf$ decoded from region tokens $\rtok_k$, and a geometry model
represents the residual by a geometry field $\rf$ decoded from patch tokens
$\ptok_j$, as in HUVR~\cite{gwilliam2026huvr}. The full reconstruction $\full$
adds $\rf$ to $\cf$ on the samples of the tile.

\subsection{Shape model}
\label{sec:method-coarse}

Since analysis differentiates the shape field, the shape field must be smooth
everywhere in its domain, whereas a field decoded patch by patch would be
discontinuous at patch borders. The shape model therefore describes the tile by
a few large overlapping regions and blends their fields where they overlap.

\begin{figure}[t]
  \centering
  \includegraphics[width=\textwidth]{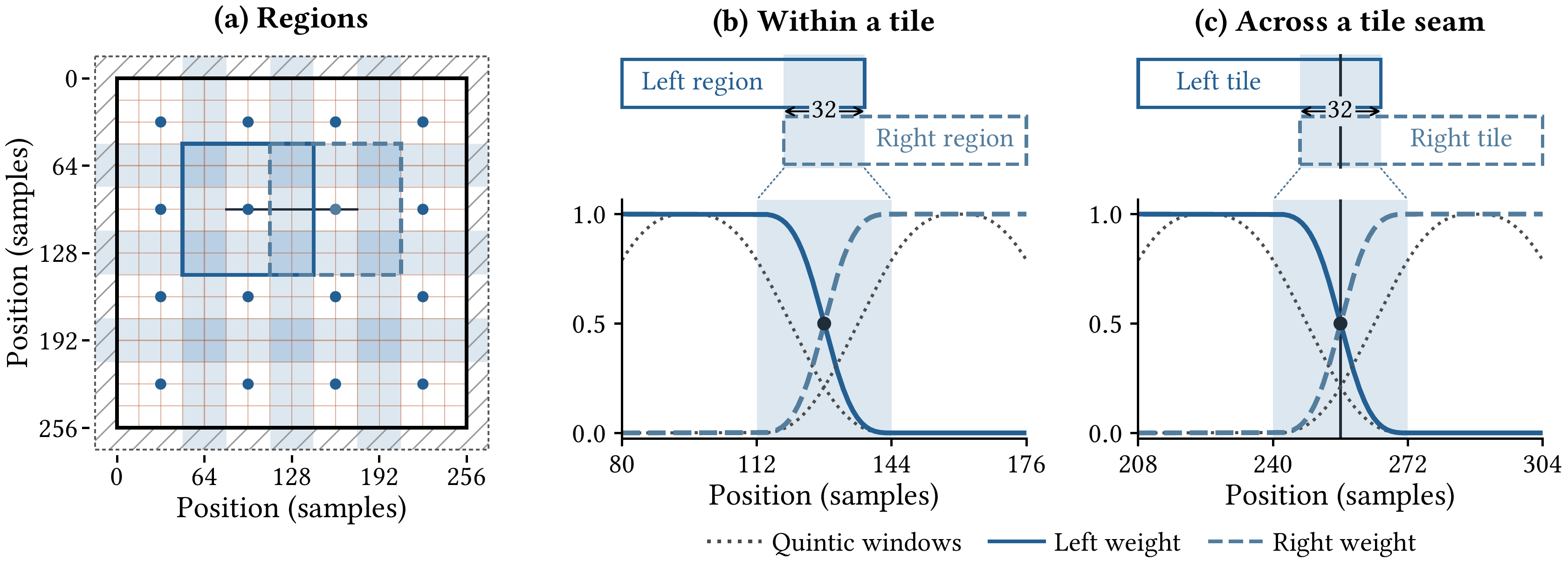}
  \caption{\textbf{Region geometry and field blending.}
  (a) Dots mark region centers on a tile of $16\times16$ patches. Two
  $96\times96$ regions, 64 samples apart, overlap by 32 samples. Hatching
  marks the 16-sample extension beyond the tile.
  (b) Along the marked line, the normalized weights sum to one and are equal
  at the midpoint of the overlap. (c) Each edge region extends 16 samples
  into the adjoining tile. Joint decoding gives the same weights across
  the seam at position 256.}
  \Description{A patch grid with two overlapping regions and a horizontal
  section through their centers. Solid and dashed outlines identify the
  regions in two enlarged sections. The dotted quintic windows fall below
  one half at the midpoint, where the two normalized weights meet at one
  half, both within the tile and across the seam.}
  \label{fig:regions}
\end{figure}

As shown in \figref{fig:regions}a, the 16 regions of a tile are squares of side
96 centered at
$\mathbf{c}_k=(64k_1+32,\,64k_2+32)$ for $k=(k_1,k_2)\in\Regions=\{0,1,2,3\}^2$.
Neighboring regions therefore overlap by 32, and the regions at the tile edge
extend 16 beyond it. The token of region $k$
decodes into a region field $\rfield_k$, a smooth function of the local
coordinate $\loc_k(\pos)=(\pos-\mathbf{c}_k)/48\in[-1,1]^2$ of a position in the
region. The region fields are blended with windows that fall smoothly from one
at the center of a region to zero at its border,
\begin{equation*}
  \eta(\xi)=
  \begin{cases}
    \psi(1-|\xi|), & |\xi|<1,\\
    0, & \text{otherwise},
  \end{cases}
  \qquad
  \win_k(\pos)=\eta\big(u_{k,1}(\pos)\big)\,\eta\big(u_{k,2}(\pos)\big),
\end{equation*}
where $u_{k,1}$ and $u_{k,2}$ are the components of $\loc_k(\pos)$ and
$\psi(\xi)=6\xi^5-15\xi^4+10\xi^3$ is the quintic fade curve of
\citet{perlin2002improving}. The shape field is the window-weighted mean of the
region fields over the set $\Live\subseteq\Regions$ of regions that contain at
least one kept patch,
\begin{equation}
  \cf(\pos)=\frac{\sum_{k\in\Live}\win_k(\pos)\,\rfield_k\big(\loc_k(\pos)\big)}
               {\sum_{k\in\Live}\win_k(\pos)},
  \label{eq:blend}
\end{equation}
where the denominator normalizes the weights so that they sum to one, as shown
in \figref{fig:regions}b. The first and second derivatives of $\psi$ vanish at
both ends of $[0,1]$, and each region field is smooth. The shape field is
therefore twice continuously differentiable on the union of the regions in
$\Live$, which covers every kept patch, so that its slope and curvature
remain continuous where one region hands over to the next. Its derivatives follow
analytically, by automatic differentiation through the region fields, the
windows and the normalization, and the slope in meters per meter is
$\tfrac{\rng}{2}\,\nabla\cf/\mathrm{GSD}$. Because the lattice continues across
tile edges, the regions of adjoining tiles can be blended in the same way.

The shape encoder $\Enc{s}$ computes the region tokens $\rtok_k$, $k\in\Live$,
in two stages. It first patchifies the normalized tile, as in a vision
transformer~\cite{dosovitskiy2020vit}. Each kept patch is flattened, linearly
embedded to a width of 384 and refined by six residual MLP blocks that act on
each patch separately,
which yields a patch embedding $\mathbf{e}_j$ that depends on patch $j$ alone. A
no-data patch can therefore be left out without changing the embeddings of the
others. These embeddings are internal to the encoder and are distinct from the
patch tokens of the geometry model. In the second stage, each region $k$
carries a feature vector of width 384, initialized as a learnable vector plus an
MLP of the mean embedding of its kept patches, and two region blocks refine these
features with eight-head attention~\cite{vaswani2017attention}. In each block, a region first
gathers the content of its area by cross-attention to the embeddings of the
patches it covers, with rotary position embeddings~\cite{su2024roformer} that
make the attention depend on the position of each patch relative to the region
center. The regions then exchange information through region self-attention,
i.e., self-attention among their features. Since neighboring region fields are blended where they overlap, a
region needs to agree with its neighbors rather than with the whole tile, and
region self-attention is therefore restricted to the $3\times3$ neighborhood of
each region. At the tile edge, some of these neighbors lie in the adjoining
tile, which the encoder does not see, and a learnable boundary embedding takes
the place of each such neighbor. A linear projection of the final feature of
region $k$ gives its region token $\rtok_k\in\R^{64}$. The layers of both encoders
are detailed in \appref{supp:method-encoders}.

Each region token is decoded by a SIREN~\cite{sitzmann2020siren} whose weights
are shared by all regions of all tiles and whose hidden layers are modulated by
the token. The shape modulation generator $\Gen{s}$, an MLP with two hidden
layers of width 1,024 and GELU activations, maps a token to an amplitude vector
$\boldsymbol{\alpha}_\ell$ and a phase vector $\boldsymbol{\varphi}_\ell$ for
each hidden layer $\ell$ of the shape SIREN $\Siren{s}$. The phase shifts the
argument of the sine of the layer, and the amplitude scales its output,
\begin{equation}
  \mathbf{h}_0=\loc,\qquad
  \mathbf{h}_{\ell+1}=\boldsymbol{\alpha}_\ell\odot
  \sin\!\big(\omega_0\,(W_\ell\mathbf{h}_\ell+\mathbf{b}_\ell)+\boldsymbol{\varphi}_\ell\big),
  \quad \ell=0,1,2,\qquad
  \Siren{}\big(\loc;\{\boldsymbol{\alpha}_\ell,\boldsymbol{\varphi}_\ell\}\big)=W_3\mathbf{h}_3+\mathbf{b}_3,
  \label{eq:siren}
\end{equation}
where the weights $W_\ell$ and biases $\mathbf{b}_\ell$ are shared, $\odot$ is
the element-wise product and $\omega_0$ sets the frequency of the sine. With
$\boldsymbol{\alpha}_\ell=\mathbf{1}$ and $\boldsymbol{\varphi}_\ell=\mathbf{0}$,
the layer is a plain SIREN layer. The amplitude modulation follows
\citet{mehta2021modulated}, and HUVR+SIREN~\cite{feng2026rethinking} adds the
phase. The shape SIREN has three hidden layers of width 64 with $\omega_0=8$.

The file stores quantized tokens, so the shape field is decoded from quantized
region tokens. Quantization with step $\Delta$ rounds each component of a token,
\begin{equation}
  \Quant_{\Delta}(\rtok)=\Delta\,\operatorname{round}(\rtok/\Delta),
  \label{eq:quant}
\end{equation}
and region tokens use the step $\stepr=0.01$. The region field is then
$\rfield_k(\loc)=\Siren{s}\big(\loc;\Gen{s}(\Quant_{\stepr}(\rtok_k))\big)$.
Rounding has zero gradient almost everywhere, so training uses the
straight-through estimator~\cite{bengio2013ste}, which replaces
$\Quant_{\Delta}(\rtok)$ by $\rtok+\sg\big(\Quant_{\Delta}(\rtok)-\rtok\big)$,
where the stop-gradient $\sg(\cdot)$ is the identity with zero gradient.

The shape field is trained toward the shape target $\target$, the tile smoothed
by a Gaussian kernel $G_\sigma$ and normalized by the smoothed mask,
\begin{equation}
  \target=\frac{G_\sigma*(\zn\,\valid)}{G_\sigma*\valid},
  \label{eq:target}
\end{equation}
so that near the tile edge and next to no-data samples the target is a weighted
mean of valid samples. Away from these, $\target$ is the terrain at scale
$\sigma$ in Gaussian scale space~\cite{lindeberg1994scalespace}. We set
$\sigma=8$ samples, half the side of a patch, which is also the scale at which
the shape field serves slope and critical-point analysis. At this $\sigma$, the
Gaussian retains less than 1\% of the amplitude of wavelengths shorter than a
patch, which are left to the patch tokens, and more than 87\% of the amplitude
of wavelengths longer than a region, which the region tokens describe. Analysis reads the slope of the shape field as well
as its elevation, so the shape loss penalizes the error $e=\cf-\target$ in both,
\begin{equation}
  \Loss_{\mathrm{s}}=\operatorname*{mean}_{\pos\in\Grid_{\valid}}e(\pos)^2
  +\gradw\sum_{d=1}^{2}\operatorname*{mean}_{\pos\in\Grid_d}
  \big(\partial_d e(\pos)\big)^2,
  \label{eq:coarse-loss}
\end{equation}
where the second term is the gradient matching term of
ImplicitTerrainV2~\cite{feng2026implicitterrainv2}, $\partial_d e$ is a
central-difference estimate of the derivative of $e$ along axis $d$, defined in
\appref{supp:method-normalization}, $\Grid_d$ holds the samples whose two
neighbors along $d$ are valid, and $\gradw=0.02$.

\subsection{Geometry model}
\label{sec:method-fine}

The geometry model stores, patch by patch, the detail that the shape field
leaves out. Its encoder $\Enc{g}$ reads the residual between the normalized
tile and the shape field decoded from the quantized region tokens,
\begin{equation*}
  \ptok_j=\Enc{g}\big((\zn-\sg(\cf))\,\valid\big)_j,
  \qquad j\in\Kept,
\end{equation*}
so that it sees the same shape field that decoding the file produces. Each
patch is encoded on its own, by a patch-embedding stack of the same form and size
as in the shape encoder, with its own weights, followed by a linear projection, so
that the patch token $\ptok_j\in\R^{32}$ depends only on the residual of its own
patch.

The geometry modulation generator $\Gen{g}$ has the same form and size as
$\Gen{s}$, and the geometry SIREN $\Siren{g}$ has the form of
\eqnref{eq:siren}, with three hidden layers of width 128 and $\omega_0=10$.
They decode each quantized patch token into a patch field over its patch,
\begin{equation*}
  \rf(\pos)=\Siren{g}\big(\loc_j(\pos);\Gen{g}(\Quant_{\stepp\mult}(\ptok_j))\big)
  \qquad\text{for } \pos \text{ in patch } j,
\end{equation*}
where $\loc_j(\pos)\in[-1,1]^2$ is the local coordinate in patch $j$, and
$\rf=0$ over no-data patches. Patch tokens are quantized with the step
$\stepp\mult$, a multiple $\mult$ of the base step $\stepp=0.02$, and a larger
multiplier gives a smaller file at the cost of a larger rounding error.
Training uses the base step, $\mult=1$, and contains no term for the file size.
The file size is instead set after training through the multiplier, which each
tile chooses when its file is written, so that one trained model yields files of
many sizes without retraining.

Since patch fields are decoded independently, the geometry field may be
discontinuous at patch borders. At decoding, a fixed deblocking filter $\Smooth$
smooths these discontinuities,
like the deblocking filters of block-based video
codecs~\cite{list2003deblocking}. Across each border between two kept patches,
it replaces the two samples $\rf_\rho$ and $\rf_{\rho+1}$ on either side of the
border by
\begin{equation*}
  \rf'_\rho=\tfrac{1}{16}\big(3\rf_{\rho-1}+10\rf_\rho+3\rf_{\rho+1}\big),\qquad
  \rf'_{\rho+1}=\tfrac{1}{16}\big(3\rf_\rho+10\rf_{\rho+1}+3\rf_{\rho+2}\big),
\end{equation*}
where $\rf_{\rho-1}$ and $\rf_{\rho+2}$ are their outer neighbors along the axis
across the border. The shape field is a continuous function of position,
whereas the full reconstruction $\full=\cf+\Smooth(\rf)$ is defined on the
samples $\Grid$, on which the filter acts. It is mapped back to meters by the inverse
of \eqnref{eq:normalization}. Training uses the geometry field without the filter.

The geometry loss compares the sum of the two fields with the tile on the valid
samples,
\begin{equation}
  \Loss_{\mathrm{g}}=\operatorname*{mean}_{\pos\in\Grid_{\valid}}
  \big(\sg(\cf(\pos))+\rf(\pos)-\zn(\pos)\big)^2.
  \label{eq:fine-loss}
\end{equation}
As in the straight-through estimator, the stop-gradient leaves the forward pass
unchanged and only blocks the gradient. Applied to the shape field here and in
the input of the geometry encoder, it prevents the geometry loss from changing
the shape model, which learns from its own target alone. The shape field thus
remains the smoothed tile that analysis reads, while the geometry model learns
to correct the shape field it receives.

\subsection{Entropy coding and the neural terrain format}
\label{sec:method-file}

The neural terrain format codes the quantized tokens with an arithmetic
coder~\cite{witten1987arithmetic}, which writes each token component in about
$-\log_2 P$ bits, where $P$ is the probability that an entropy model assigns to
its value. A component that the model predicts well thus costs few bits.
Following learned image compression~\cite{balle2018hyperprior,minnen2018joint},
our context entropy model predicts each component from the tokens already
decoded. It combines established context models from this field and adapts
them to the grids of tokens.

\begin{figure}[!htbp]
  \centering
  \includegraphics[width=\textwidth]{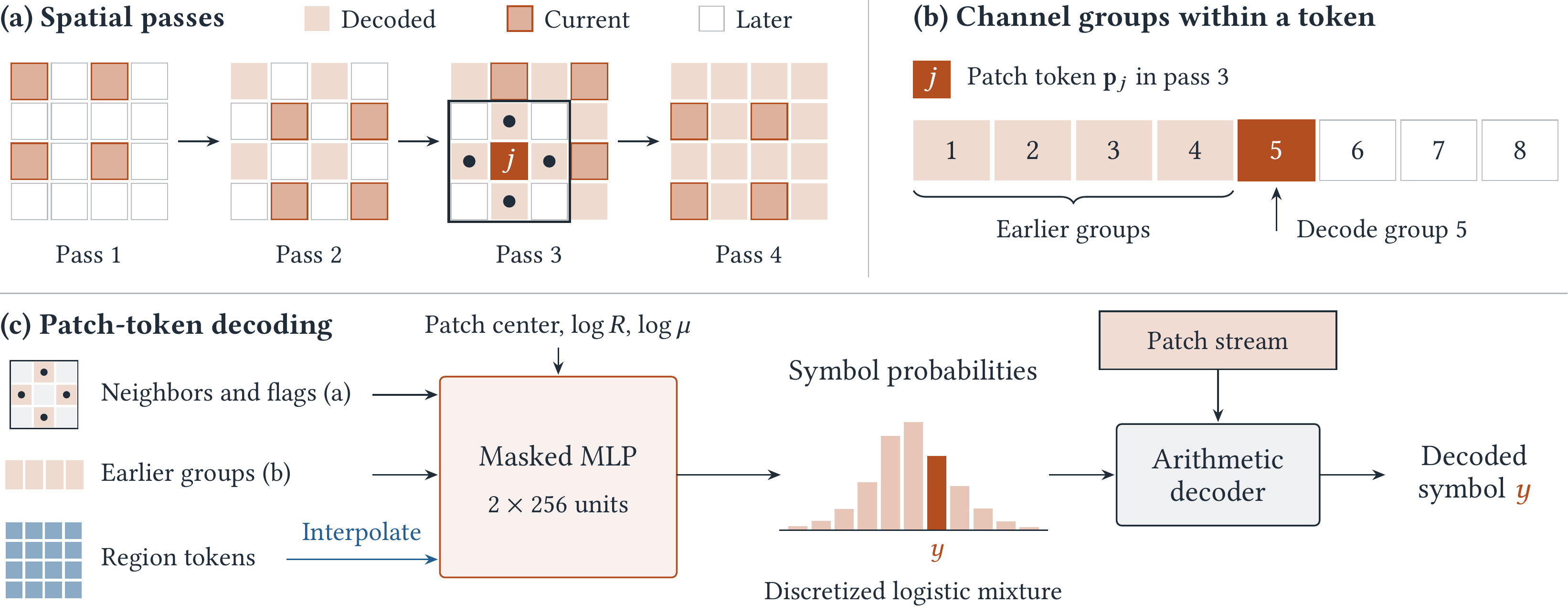}
  \caption{\textbf{Context entropy coding.}
  (a) In pass 3, the marked patch token has four decoded neighbors (dots).
  (b) Within this token, groups 1--4 provide context for group 5.
  (c) The arithmetic decoder uses the predicted probabilities and the patch
  stream to recover the symbol $y$ (illustrative distribution).
  Both streams take four passes of eight groups each, with four components
  per group for patch tokens and eight for region tokens.}
  \Description{Four grids show the order in which tokens become available.
  The four axial neighbors of the selected token precede it and the diagonals
  follow it. A masked MLP uses available neighbors, earlier channel groups,
  token position and elevation range to predict symbol probabilities. The
  patch model also uses interpolated region tokens and the step multiplier.}
  \label{fig:entropy}
\end{figure}

The tokens of a stream lie on a grid, $4\times4$ for region tokens and
$16\times16$ for patch tokens. Neighboring tokens describe neighboring terrain
and are therefore correlated, as are the components within a token. The model
exploits both correlations, as \figref{fig:entropy} shows. Across tokens, the grid is split by the
parity of its row and column indices into four interleaved subsets that are
coded in turn, a four-pass extension of the checkerboard context
model~\cite{he2021checkerboard}. Each token outside the first subset is thus
predicted from its neighbors in the earlier subsets. Within a token, the 64 or
32 components are coded in eight groups, and each group is also predicted from
the earlier groups of the same token, as in the channel-wise context model of
\citet{minnen2020channel}. For each component, an MLP gives the probability of
every integer value as a mixture of discretized logistic
distributions~\cite{salimans2017pixelcnnpp}. Two such models code the region
tokens and the patch tokens, respectively. The patch-token model is
additionally conditioned on the region tokens, which describe the terrain around
each patch, and on the patch-token step, so that a single model codes patch
tokens at every step. Both models are fitted after training, with the shape and
geometry models held fixed, to minimize the expected code length. They compute
in fixed-point integer arithmetic, so that the encoder and the decoder obtain
identical probabilities on any processor. Decoding a file thus requires the two
context entropy models, the modulation generators and the shared SIRENs.

A file begins with a 27-byte header that holds the offset $\off$, the range
$\rng$, the GSD and the index of the patch-token step. When the tile has a
no-data patch, a patch mask with one bit per patch follows, from which the
decoder recovers the region set $\Live$. The region-token stream, preceded by
its length, and the patch-token stream complete the file. The first part of the
file, up to the end of the region-token stream, can be decoded separately into
the shape field. Region tokens are quantized with the
same step at every file size, so this shape field does not depend on the size
of the file.

The patch-token step is chosen per tile when its file is written. The step grid
holds the steps $\stepp\mult$ for 13 multipliers $\mult\in\mathcal{M}$ from 1 to 32. Conversion codes the tile at
every step of the grid, decodes each candidate with the deblocking filter and
keeps the multiplier
\begin{equation}
  \mult^\star=\operatorname*{arg\,min}_{\mult\in\mathcal{M}}
  \big(-\mathrm{PSNR}(\mult)+\ratew\,\mathrm{bytes}(\mult)\big),
  \label{eq:step-selection}
\end{equation}
where $\mathrm{PSNR}(\mult)$ is the PSNR of the decoded full reconstruction on
the valid samples of the tile and $\mathrm{bytes}(\mult)$ is the size of the
whole file. Each value of the trade-off $\ratew$, in decibels per byte, gives
one configuration of the converter, with a mean file size and a mean accuracy
over the tiles, and a larger $\ratew$ favors smaller files. The finest
configuration has $\ratew=0$ and keeps the most accurate step of each tile.
Algorithm~\ref{alg:conversion} summarizes the conversion of a tile. The context
entropy models, the layout and the step selection are detailed in
\appref{supp:method-entropy} to \appref{supp:method-steps}.

\begin{algorithm}[t]
  \caption{\textbf{Feed-forward conversion of a terrain tile into a neural terrain format file.}}
  \label{alg:conversion}
  \begin{algorithmic}[1]
    \Require elevations $\zel$ on $\Grid$, GSD, trade-off $\ratew$
    \Ensure neural terrain format file $F$
    \State $\valid,\Kept,\Live\gets$ valid-sample mask, kept patches and the regions that contain them
    \State $\off,\rng,\zn\gets$ normalization of $\zel$ \Comment{\eqnref{eq:normalization}}
    \State $\rtok_k\gets\Enc{s}(\zn)_k$, $k\in\Live$
    \State $\cf\gets$ blend of the region fields of $\Quant_{\stepr}(\rtok_k)$ \Comment{\eqnref{eq:blend}}
    \State $\ptok_j\gets\Enc{g}\big((\zn-\cf)\,\valid\big)_j$, $j\in\Kept$
    \For{$\mult\in\mathcal{M}$}
      \State $F_{\mult}\gets$ header, $\Quant_{\stepr}(\rtok_k)$ and $\Quant_{\stepp\mult}(\ptok_j)$, entropy-coded
      \State decode $F_{\mult}$ and score it by $c_{\mult}=-\mathrm{PSNR}(\mult)+\ratew\,\mathrm{bytes}(\mult)$
    \EndFor
    \State \Return $F_{\mult^\star}$ with $\mult^\star=\arg\min_{\mult}c_{\mult}$, ties going to the larger step \Comment{\eqnref{eq:step-selection}}
  \end{algorithmic}
\end{algorithm}

\subsection{Masked training for incomplete tiles}
\label{sec:method-nodata}

DEM tiles are often incomplete, with no-data areas at the edges of surveys and
wherever a source has gaps. Our representation accommodates such tiles
directly, because both encoders start from patch embeddings that depend on one
patch alone. Only the kept patches $\Kept$ receive patch tokens and only the
regions in $\Live$ receive region tokens, so that a no-data patch costs no bytes
and its geometry field is zero. A region outside $\Live$ takes no part in
blending, and its neighbors see the boundary embedding in its place, as at the
tile edge. No-data samples inside a kept patch enter the encoders as zeros of
the normalized tile and are excluded from the normalization, the shape target
and both losses.

Leaving out patches, however, changes the input of the region blocks, and a
model trained only on complete tiles never encounters such inputs. We therefore
train the encoders with random masking, in the manner of masked
autoencoders~\cite{he2022mae}. Half of the tiles of every training batch receive
a random mask, which either turns scattered patches or blocks of patches into
no-data patches or hides a square or a stripe of samples that cuts across
patches, and a patch left without a valid sample becomes a no-data patch. The
encoders thereby learn to represent the kept patches of an incomplete tile as
they would in a complete one, which makes the representation robust to missing
data without filling the gaps.

\subsection{Joint decoding across tiles}
\label{sec:method-tiles}

Tiles are converted independently, so that a DEM can be converted in parallel
and every neural terrain format file is self-contained. Analysis over an area
larger than one tile, however, requires one surface across the seams, i.e., the
boundaries between adjoining tiles. Since a region field depends on its own
token alone and is a continuous function of position, the shape fields of
several tiles can be decoded jointly by blending all their region fields in one
coordinate frame, as shown in \figref{fig:regions}c. A file thus serves two
shape fields. Its own shape field, decoded from its region tokens alone,
underlies its full reconstruction, because its patch tokens encode the residual
against that shape field. The jointly decoded shape field, to which the file
contributes its regions, serves analysis across tiles.

Let positions $\mathbf{y}$ on the ground be measured in meters in a common
coordinate reference system, and let tile $i$ have its corner at
$\mathbf{a}_i$, so that $\pos_i(\mathbf{y})=(\mathbf{y}-\mathbf{a}_i)/\mathrm{GSD}_i$
is the position of $\mathbf{y}$ in tile $i$. Each tile has its own
normalization and its own region set $\Live_i$, so its region fields are first
mapped back to meters,
\begin{equation*}
  \bar{\rfield}_{i,k}(\loc)=\off_i+\tfrac{\rng_i}{2}\big(\rfield_{i,k}(\loc)+1\big)
  \qquad\text{for } k\in\Live_i,
\end{equation*}
and then blended over the regions $\Live^{\ast}=\{(i,k)\mid k\in\Live_i\}$ of
all tiles into the jointly decoded shape field in meters,
\begin{equation}
  \cf^{\mathrm{joint}}(\mathbf{y})=
  \frac{\sum_{(i,k)\in\Live^{\ast}}\win_k\big(\pos_i(\mathbf{y})\big)\,
        \bar{\rfield}_{i,k}\big(\loc_k(\pos_i(\mathbf{y}))\big)}
       {\sum_{(i,k)\in\Live^{\ast}}\win_k\big(\pos_i(\mathbf{y})\big)}.
  \label{eq:joint}
\end{equation}
\eqnref{eq:joint} requires only the placement of each tile. For tiles cropped from
one gridded source, which share the GSD and the coordinate reference system, the regions of all
tiles lie on one lattice of stride 64. Two edge regions that meet at a seam then
overlap by 32, 16 on each side, and are blended with the same normalized
windows as two regions within a tile, so that the jointly decoded shape field is
one continuous surface with analytic derivatives across the seam.

Joint decoding blends the parts of the edge regions that extend beyond a tile
with the adjoining tile, but the shape loss of a tile covers only the samples
inside it, so these parts would never be supervised. We therefore add a seam
loss on mosaics. Every training batch contains a $2\times2$ mosaic of adjoining
training tiles, each of which is normalized and encoded on its own, as at
conversion, before their shape fields are decoded jointly by
\eqnref{eq:joint}. The seam loss compares this jointly decoded shape field with
the shape target of the whole mosaic, $\target^{\mathrm{mosaic}}$, obtained by
applying \eqnref{eq:target} in meters across the seams. It is evaluated on the
set $\Grid_{\mathrm{seam}}$ of valid samples within 16 samples of an internal
seam,
\begin{equation}
  \Loss_{\mathrm{seam}}=\operatorname*{mean}_{\mathbf{y}\in\Grid_{\mathrm{seam}}}
  \bigg(\frac{\cf^{\mathrm{joint}}(\mathbf{y})-\target^{\mathrm{mosaic}}(\mathbf{y})}{\rng_{i(\mathbf{y})}/2}\bigg)^2,
  \label{eq:seam-loss}
\end{equation}
where $i(\mathbf{y})$ is the tile that contains $\mathbf{y}$, so that the error
is measured in the normalized units of that tile.

\subsection{Training and post-training refinement}
\label{sec:method-training}

The shape model and the geometry model are trained jointly, end to end, on
the objective
\begin{equation*}
  \Loss=\frac{1}{|\mathcal{B}|}\Big[\sum_{i\in\mathcal{B}}
  \big(\Loss_{\mathrm{s},i}+\Loss_{\mathrm{g},i}\big)
  +4\,\Loss_{\mathrm{seam}}\Big],
\end{equation*}
where a batch $\mathcal{B}$ holds 32 tiles, among them the four tiles of the
mosaic, $\Loss_{\mathrm{s},i}$ and $\Loss_{\mathrm{g},i}$ are the shape and
geometry losses of tile $i$, and the seam loss, a single mean over the mosaic,
has weight four, so that it counts as much as the losses of the four tiles of
the mosaic. The composition of the batches and the training schedule are given
in \secref{sec:exp-setup}.

A token predicted by a shared encoder is in general less accurate than the best
token for its tile, a difference known as the amortization
gap~\cite{cremer2018inference}. Post-training refinement, an optional step,
narrows the gap at the cost of conversion time. It optimizes the tokens of a tile from their
feed-forward values with the networks held fixed, as in semi-amortized
inference~\cite{kim2018savae} and in our earlier study~\cite{feng2026rethinking}.
The region tokens are refined first, against the shape loss. The geometry
encoder then encodes the residual against the refined shape field, and the patch
tokens are refined against the geometry loss with $\Smooth(\rf)$ in place of
$\rf$, as at decoding. Both use the straight-through estimator, as in training.

\section{Experiments}
\label{sec:experiments}

\subsection{Experimental setup}
\label{sec:exp-setup}

\textbf{Dataset.}
We curate a dataset of terrain tiles from 13 public elevation sources. The
sources range from national terrain models of 0.5--1\,m GSD from airborne lidar
and aerial imagery, such as swissALTI3D~\cite{swissALTI3D}, AHN5~\cite{ahn} and
the USGS 3DEP 1\,m DEM~\cite{usgs3dep,stoker2022threedep}, through national and
coastal models, such as the National Land Survey of Finland Elevation model
2\,m~\cite{nls2m} and NOAA CUDEM~\cite{amante2023cudem}, to global and regional
products of 30\,m GSD and coarser, such as FABDEM~\cite{hawker2022fabdem} and
MERIT DEM~\cite{yamazaki2017merit}. Land tiles come from terrain models and seafloor
tiles from bathymetric models. Each tile holds $256\times256$ elevation samples
at the GSD of its source, with at most 2\% no-data samples. The tiles are
grouped by GSD into the six GSD groups of \tabref{tab:dataset}, \grp{1} to
\grp{6}. From the sources of each of the groups \grp{1} to \grp{5}, we sample
9,000 training tiles and about 500 validation and 500 test tiles, stratified by
relief, landform and roughness. Within each group and source, the three
splits come from disjoint geographic areas. The few GEBCO
tiles~\cite{gebco2026grid} of \grp{6} lie above 250\,m GSD and appear only in
the training and validation splits.

\textbf{Implementation details.}
With the network sizes given in \secref{sec:method}, our shared model has 24.7
million trainable parameters,
21.3 million in the two encoders and 3.4 million in the decoding networks,
i.e., the modulation generators and the shared SIRENs. One set of networks
serves every source and GSD. It is trained once, for 90,000 updates with AdamW,
on batches of 32 tiles. Each batch holds one $2\times2$ mosaic of adjoining
tiles from \grp{1} or \grp{2}, the only groups whose tiles adjoin, and 28
single tiles drawn so that each group appears in proportion to its share of the
training tiles. Tiles are randomly flipped and rotated by multiples of
$90^\circ$.

\begin{table}[t]
\small
\caption{\textbf{GSD groups of the dataset.} GSD range, sources and number of tiles per split. The groups
\grp{1} to \grp{5} are evaluated, and \grp{6} contributes training and validation tiles only. Seafloor
sources are marked with an asterisk.}
\label{tab:dataset}
\setlength{\tabcolsep}{4pt}\tablerules
\begin{tabular}{@{}l l I >{\raggedright\arraybackslash}p{0.43\textwidth} I r r r@{}}
\toprule
Group & GSD & Sources & Training & Validation & Test \\
\midrule
\grp{1} & ${<}1.5$\,m & swissALTI3D~\cite{swissALTI3D}, AHN5 DTM~\cite{ahn}, USGS 3DEP 1\,m DEM~\cite{usgs3dep,stoker2022threedep} & 9,000 & 501 & 501 \\
\grp{2} & 1.5--6\,m & National Land Survey of Finland Elevation model 2\,m~\cite{nls2m}, USGS NED 1/9$''$~\cite{usgs3dep}, NOAA CUDEM 1/9$''$~\cite{amante2023cudem} & 9,000 & 501 & 501 \\
\grp{3} & 6--15\,m & USGS 3DEP 1/3$''$ DEM~\cite{usgs3dep}, NOAA CUDEM 1/3$''$*~\cite{amante2023cudem} & 9,000 & 500 & 500 \\
\grp{4} & 15--60\,m & FABDEM~\cite{hawker2022fabdem}, GMRT*~\cite{ryan2009gmrt} & 9,000 & 500 & 500 \\
\grp{5} & 60--250\,m & MERIT DEM~\cite{yamazaki2017merit}, EMODnet Bathymetry DTM*~\cite{emodnet2024dtm} & 9,000 & 500 & 500 \\
\grp{6} & ${>}250$\,m & GEBCO grid*~\cite{gebco2026grid} & 18 & 2 & 0 \\
\midrule
Total & & & 45,018 & 2,504 & 2,502 \\
\bottomrule
\end{tabular}
\end{table}

\textbf{Compared methods.}
We compare our method with methods that convert a tile without per-tile
optimization, namely the amortized INRs TransINR~\cite{chen2022transinr},
Functa~\cite{dupont2022functa}, HUVR~\cite{gwilliam2026huvr} and
HUVR+SIREN~\cite{feng2026rethinking}, our adaptation of HUVR with a SIREN
coordinate network, and with the error-bounded raster codecs
SZ3~\cite{liang2022sz3} and LERC~\cite{esri2021lerc}. The amortized INRs are
trained on our training split for as long as our model. Their latents are
quantized at a range of steps and arithmetic-coded with a factorized entropy
model, i.e., with one probability table per channel, which gives each of them a
file. Functa coded in this way follows COIN++~\cite{dupont2022coinpp}. To
separate the effect of our tokens from that of their coding, the ablation study
in \secref{sec:exp-design} also codes our tokens in this way, with one step for
all tiles and without the deblocking filter. SZ3 and LERC are run over a range of error bounds. The
raster codec ZFP~\cite{lindstrom2014zfp} is reported in the appendix only, since
its files take at least 4.6\,KB per tile and reach only 12.2\,dB at the largest
matched file size. Methods that optimize a network for each tile, such as
ImplicitTerrain~\cite{feng2024implicitterrain} and
ImplicitTerrainV2~\cite{feng2026implicitterrainv2}, are not compared for
accuracy, since their per-tile optimization is the cost that amortization
removes.

\textbf{File sizes.}
File sizes are given in KB per tile, with 1\,KB denoting 1,000 bytes, and in
bits per pixel (BPP), i.e., the number of bits of a file divided by the 65,536
samples of its tile. Over its configurations, our method gives files of
2.5--7.3\,KB per tile on average, or 0.31--0.89\,BPP, which is 36 to 104 times
smaller than the tile stored as 32-bit elevations. This range follows from the
step grid of per-tile step selection. The largest files come from the finest
configuration, at which every tile keeps the base step, at which the model is
trained, and the smallest from the coarsest step, 32 times the base step. As
\figref{fig:size-error} shows, our curve flattens toward the finest
configuration, so that finer steps would add bytes for little gain in accuracy.
In each GSD group, every method except Functa and ZFP spans our range. Methods
are therefore compared at three matched file sizes, at 10\%, 50\% and 90\% of
our range in each GSD group in logarithmic file size, by interpolating the metrics of
each method between its configurations. Averaged over the groups, the matched
file sizes are 2,788, 4,257 and 6,501 bytes, which we write as 2.8, 4.3 and
6.5\,KB, or 0.34, 0.52 and 0.79\,BPP. The files of Functa stay below 1.7\,KB
per tile, so Functa is compared by its file size--error curve, which shows
every method over its whole range of file sizes.

\textbf{Metrics.}
The full reconstruction serves storage and is compared with the reference
elevations by PSNR, elevation RMSE, p99 absolute error and gradient RMSE. PSNR
relates the elevation RMSE to the elevation range of each tile, with a floor for
nearly flat tiles. The p99 absolute error is the 99th percentile of the absolute
elevation error, and gradient RMSE is the RMSE of the slope vector in meters per
meter, computed by central differences on the decoded raster of each method.

The shape field serves analysis and is compared with the shape target of
\eqnref{eq:target}, i.e., the reference tile smoothed by a Gaussian kernel of
$\sigma=8$ samples. Its elevation RMSE is computed as for the full
reconstruction, and its gradient RMSE uses its analytic gradient, i.e., the
exact derivative obtained by differentiating the decoded field. Its topology is
compared through critical points, i.e., peaks, pits and saddles, which are
extracted from the persistence pairs of the sublevel sets of each
field~\cite{fugacci2016persistent}. The persistence of a peak or pit is the
elevation difference to the saddle at which it merges into a more prominent
feature, and a critical point is significant when its persistence is at least
5\% of the elevation range of the shape target. The significant points of the
shape field are matched to those of the shape target by the Hungarian
algorithm~\cite{kuhn1955hungarian}, and a matched pair at most $\sigma=8$ samples apart
counts as a true positive, which gives the critical-point F1. The bottleneck
distance between the persistence diagrams of the two
fields~\cite{cohensteiner2007stability}, relative to the elevation range of the
shape target, measures how much the persistence of the critical points changes.

\textbf{Protocol.}
Settings of every method are chosen on the validation split, and accuracy is
reported on the test split. Timing, per-tile fitting, refinement and the
separate gains of the deblocking filter and per-tile step selection use
validation tiles. Results of our method are averaged over three models trained
with different random seeds, and the no-data, seam, refinement and large-area
experiments use one of them. Times are measured on one NVIDIA RTX A6000 GPU.
Each result in this section is the mean over the tiles of a GSD group, and
group-averaged results weight the five groups \grp{1} to \grp{5} equally.
\appref{supp:experiments} describes the dataset in full and gives the settings
of the compared methods and of per-tile fitting, the exact metric definitions
and the timing protocol.

\subsection{Reconstruction accuracy at matched file sizes}
\label{sec:exp-storage}

\begin{figure}[!htbp]
  \centering
  \includegraphics[width=\textwidth]{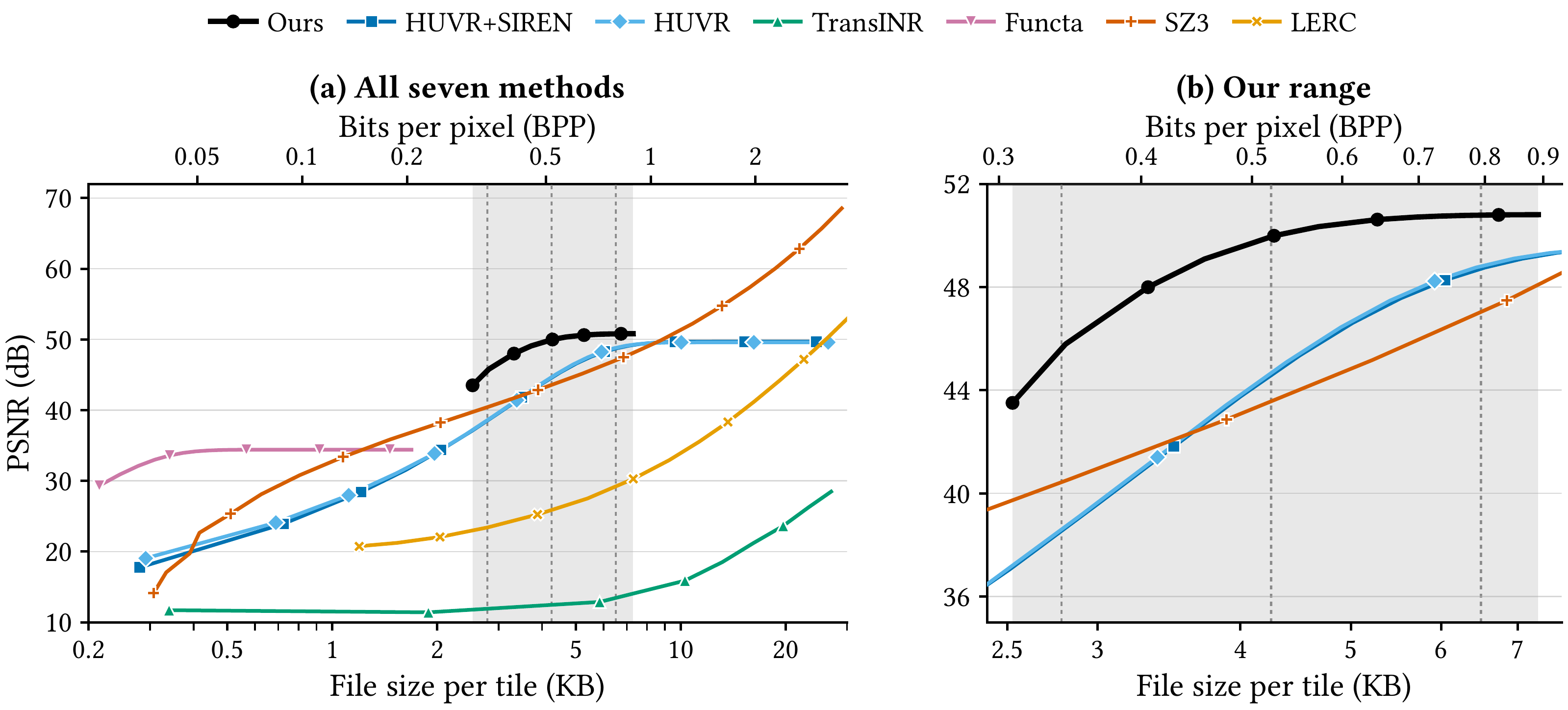}
  \caption{\textbf{File size--error curves.}
  (a) Group-averaged PSNR of the full reconstruction for seven methods.
  (b) The enlarged view spans 35--52\,dB and highlights our range
  (gray band, 2.5--7.3\,KB per tile). Both file size axes are logarithmic, and
  the top axes give the file size in bits per pixel (BPP).
  Dotted lines mark the three matched file sizes. The curves for HUVR
  and HUVR+SIREN nearly coincide.}
  \Description{The black curve rises from 43.5 to 50.8 decibels and
  stays above the other curves in the gray band. The enlarged view shows
  the gap narrowing toward the upper end of the band. SZ3 passes the
  maximum of our curve beyond the band.}
  \label{fig:size-error}
\end{figure}

\figref{fig:size-error} plots the group-averaged PSNR of every method against
file size per tile. Over our range of 2.5--7.3\,KB, our curve lies
above every other method's and rises from 43.5 to 50.8\,dB. It ends at the
finest configuration, at which every tile uses its most accurate step. The top
of our curve exceeds the best accuracy that any prior amortized INR reaches at any file
size, 49.7\,dB, which HUVR+SIREN reaches only from about 17.8\,KB per tile. SZ3
reaches the 50.8\,dB of our largest files only at about 9.5\,KB per tile. Functa reaches at
most 34.4\,dB, TransINR stays below 14\,dB at the matched file sizes, and LERC
lies more than 20\,dB below our curve there.

\tabref{tab:main-comparison} compares the methods that reach the three matched
file sizes. Our full reconstruction reaches 45.4, 49.8 and 50.8\,dB, which is
3.5--6.0\,dB above SZ3, the most accurate raster codec, 2.1--6.9\,dB above HUVR
and 2.2--6.9\,dB above HUVR+SIREN. Its elevation RMSE and gradient
RMSE are the lowest of all methods at every matched file size. At 4.3\,KB, for
example, the elevation RMSE is 1.59\,m against 2.15\,m for HUVR and 2.78\,m for
SZ3, and the gradient RMSE is 0.059\,m/m against 0.087 and 0.092\,m/m. Since
the group-averaged RMSE in meters is dominated by the coarse GSD groups, whereas
PSNR is computed relative to the elevation range of each tile, the RMSE ratios
differ from the PSNR gaps. HUVR and
HUVR+SIREN approach our accuracy only at the largest matched file size, where
they reach 48.6--48.7\,dB, whereas our method reaches 49.8\,dB already at the
middle one. SZ3 bounds the error of every sample, and at the largest matched
file size its p99 absolute error, 4.51\,m, is slightly lower than our 4.67\,m.

In our earlier study on terrain at 1\,m GSD, HUVR+SIREN improved the PSNR of
HUVR at an equal latent size~\cite{feng2026rethinking}. On this dataset of many
GSDs and with longer training than in that study, the two lie within 0.11\,dB
of each other at every matched file size once both are written into files of
equal size. In our training runs, HUVR improves more with longer training,
whereas the SIREN coordinate network converges faster, and HUVR+SIREN keeps the lower gradient RMSE at the
two smaller matched file sizes, e.g., 0.144 against 0.162\,m/m at 2.8\,KB.
Neither is consistently more accurate than SZ3. Both are 2.2--2.3\,dB below it
at 2.8\,KB and 0.6--1.4\,dB above it at the two larger sizes. Our lead over HUVR and HUVR+SIREN does not stem from
coding alone. Coded
exactly as the baselines are, our tokens still lead HUVR by 1.8\,dB at
4.3\,KB, as the ablation study in \secref{sec:exp-design} shows.

\begin{table}[t]
\footnotesize
\caption{\textbf{Full reconstruction at the three matched file sizes.} Group-averaged PSNR, elevation RMSE, p99 absolute error and gradient RMSE of each method. The file sizes are the means of the five GSD groups' matched file sizes, in bytes and in bits per pixel (BPP), and the best value in each column is in bold.}
\label{tab:main-comparison}
\setlength{\tabcolsep}{3.4pt}
\tablerules
\begin{tabular}{l I *{3}{S[table-format=2.1]} I *{3}{S[table-format=2.2]} I *{3}{S[table-format=3.2]} I *{3}{S[table-format=1.3]}}
\toprule
 & \multicolumn{3}{c I}{PSNR $\uparrow$} & \multicolumn{3}{c I}{Elevation RMSE $\downarrow$} & \multicolumn{3}{c I}{p99 absolute error $\downarrow$} & \multicolumn{3}{c}{Gradient RMSE $\downarrow$} \\
 & \multicolumn{3}{c I}{(dB)} & \multicolumn{3}{c I}{(m)} & \multicolumn{3}{c I}{(m)} & \multicolumn{3}{c}{(m/m)} \\
\midrule
File size (B) & {\num{2788}} & {\num{4257}} & {\num{6501}} & {\num{2788}} & {\num{4257}} & {\num{6501}} & {\num{2788}} & {\num{4257}} & {\num{6501}} & {\num{2788}} & {\num{4257}} & {\num{6501}} \\
BPP & {0.34} & {0.52} & {0.79} & {0.34} & {0.52} & {0.79} & {0.34} & {0.52} & {0.79} & {0.34} & {0.52} & {0.79} \\
\midrule
Ours & \bfseries 45.4 & \bfseries 49.8 & \bfseries 50.8 & \bfseries 2.36 & \bfseries 1.59 & \bfseries 1.47 & \bfseries 7.14 & \bfseries 4.96 & 4.67 & \bfseries 0.072 & \bfseries 0.059 & \bfseries 0.057 \\[3pt]
HUVR+SIREN & 38.4 & 44.4 & 48.6 & 4.11 & 2.22 & 1.71 & 11.73 & 6.68 & 5.44 & 0.144 & 0.082 & 0.065 \\
HUVR & 38.5 & 44.5 & 48.7 & 4.05 & 2.15 & 1.63 & 11.18 & 6.34 & 5.14 & 0.162 & 0.087 & 0.064 \\
TransINR & 11.9 & 12.4 & 13.4 & 98.90 & 93.04 & 81.91 & 222.07 & 207.22 & 183.65 & 0.505 & 0.524 & 0.533 \\[3pt]
SZ3 & 40.7 & 43.8 & 47.3 & 3.76 & 2.78 & 1.95 & 9.51 & 6.81 & \bfseries 4.51 & 0.113 & 0.092 & 0.070 \\
LERC & 23.4 & 25.9 & 29.2 & 27.17 & 20.58 & 14.36 & 63.08 & 42.59 & 27.87 & 0.639 & 0.625 & 0.518 \\
\bottomrule
\end{tabular}
\end{table}

Our method also leads in every GSD group. At the middle matched file size, our lead
is 3.4--8.2\,dB over SZ3 and 1.4--8.9\,dB over HUVR across the five groups, and
our method has the highest PSNR of all methods in every group and at every
matched file size. \appref{supp:exp-groups} gives the per-group table and
curves.

\subsection{Terrain analysis on the shape field}
\label{sec:exp-coarse}

Analysis reads only the first part of each file, i.e., the header and the
region-token stream, which decode to the shape field. This first part takes 691
bytes per tile on average, or 25\%, 16\% and 11\% of the three matched file
sizes. A topological terrain analysis tests whether it suffices.
\tabref{tab:coarse-field} compares the significant critical points of the shape
field and their persistence with those of the shape target, together with its
elevation and gradient errors, in every GSD group. Its critical-point F1 is
0.95--0.97 in every group and 0.962 group-averaged, so that the significant
peaks, pits and saddles of the two fields correspond almost one to one. Its gradient RMSE is at most
$3.14\times10^{-3}$\,m/m, a slope error below $0.2^\circ$, and its bottleneck
distance is at most $6.2\times10^{-3}$ of the shape target's elevation range, so
the persistence of critical points changes by less than 1\% of the elevation
range. The
elevation RMSE grows with GSD, as tiles at coarser GSDs cover more relief, from
0.016\,m in \grp{1} to 0.79\,m in \grp{5}, and is 0.29\,m group-averaged. Slope and critical points at the scale of the shape target can
therefore be computed from 11--25\% of a file at the matched file sizes, on a surface with an analytic
gradient.

\begin{table}[t]
\small
\caption{\textbf{Shape field decoded from the first part of each neural terrain format file.} Critical-point F1 on significant peaks, pits and saddles, gradient RMSE, bottleneck distance relative to the shape target's elevation range and elevation RMSE of the shape field against the shape target, by GSD group. Bytes read run from the start of the file to the end of the region-token stream, the only part of the file the shape field needs.}
\label{tab:coarse-field}
\tablerules
\begin{tabular}{l I S[table-format=1.3] I S[table-format=1.2] I S[table-format=1.2] I S[table-format=1.3] I S[table-format=3.0]}
\toprule
GSD group & {Critical-point} & {Gradient} & {Bottleneck} & {Elevation} & {Bytes read} \\
 & {F1 $\uparrow$} & {RMSE $\downarrow$} & {distance $\downarrow$} & {RMSE $\downarrow$} & {(B)} \\
 & & {($10^{-3}$\,m/m)} & {($10^{-3}$)} & {(m)} & \\
\midrule
\grp{1} (${<}1.5$\,m) & 0.957 & 3.14 & 6.12 & 0.016 & 614 \\
\grp{2} (1.5--6\,m) & 0.972 & 2.16 & 3.69 & 0.048 & 679 \\
\grp{3} (6--15\,m) & 0.971 & 2.50 & 3.91 & 0.174 & 687 \\
\grp{4} (15--60\,m) & 0.960 & 2.21 & 5.04 & 0.428 & 735 \\
\grp{5} (60--250\,m) & 0.953 & 1.55 & 6.21 & 0.791 & 741 \\
\midrule
Group-averaged & 0.962 & 2.31 & 4.99 & 0.291 & 691 \\
\bottomrule
\end{tabular}
\end{table}

\begin{figure}[!htbp]
  \centering
  \includegraphics[width=\textwidth]{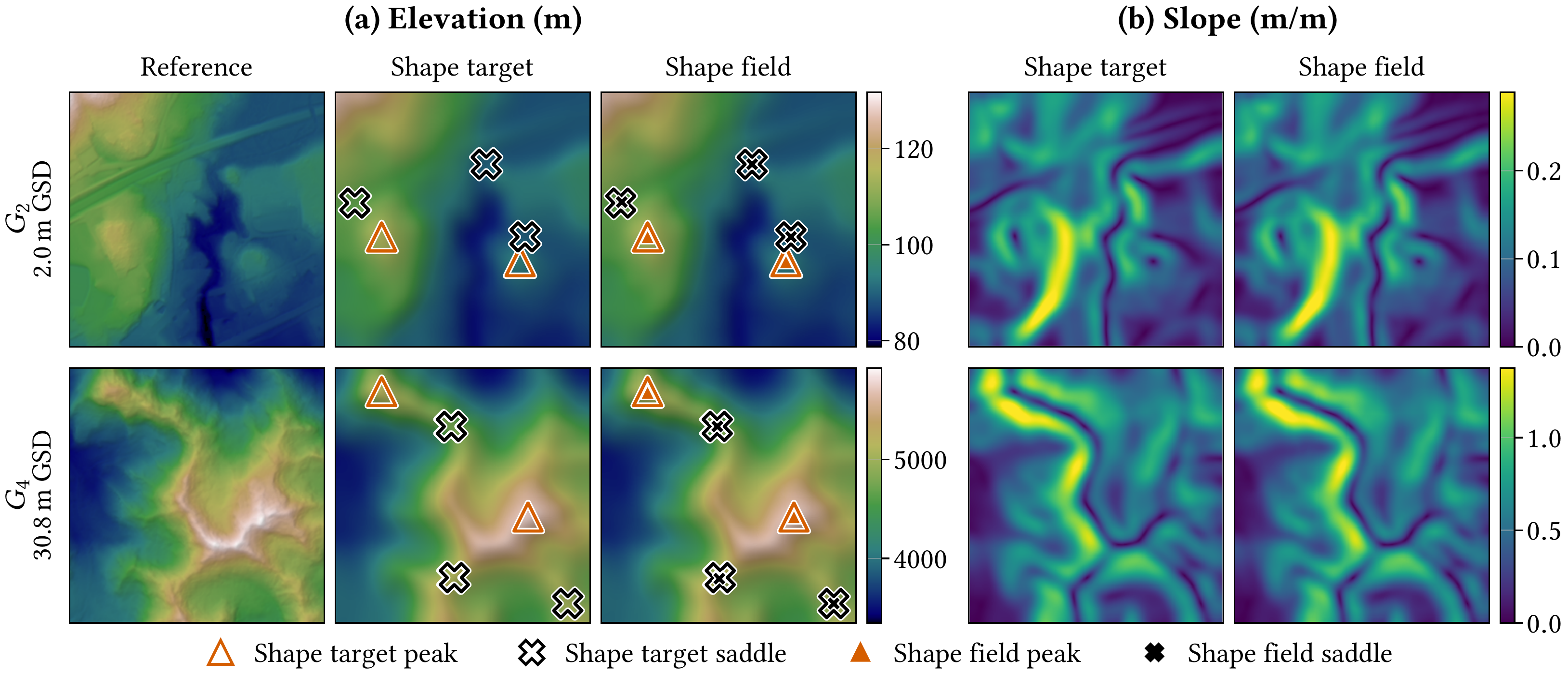}
  \caption{\textbf{Analysis on the shape field.}
  (a) Open markers show significant critical points of the shape target.
  Filled markers locate their counterparts in the shape field decoded from
  the first part of the file. (b) Slope magnitude from the analytic gradient of the
  shape field agrees with that of the target. Each row shares one scale
  per quantity. The test tiles are from the National Land Survey of Finland
  Elevation model 2\,m (top, CC BY 4.0) and FABDEM v1.2, University of Bristol
  (bottom, CC BY-NC-SA 4.0).}
  \Description{Each row shows reference elevations, the shape target and
  the decoded shape field, followed by the two slope maps. The filled peak
  triangles and saddle crosses fall near the centers of the open markers.
  The steep slopes follow the same valley sides in both maps.}
  \label{fig:coarse-analysis}
\end{figure}

\figref{fig:coarse-analysis} illustrates this analysis on two tiles from
different GSD groups, with the slope of the shape field beside that of the
shape target and its significant critical points over those of the shape
target.

A coarser copy of the raster with the same number of bytes, such as the
overview kept in a Cloud Optimized GeoTIFF~\cite{ogc2023cog}, serves this
analysis much less well. We take the $32\times32$ overview of each tile, i.e.,
the mean of each $8\times8$ block, code it with SZ3 and interpolate it by a
bicubic spline. We also code the whole tile with SZ3 and smooth the decoded
raster by the Gaussian kernel of the shape target. These fields are compared
with the shape target by the metrics of \tabref{tab:coarse-field}, at the bytes
read of our method in each GSD group. The interpolated overview keeps detail finer
than the scale of the shape target and reaches a critical-point F1 of only
0.39. Smoothed by the same Gaussian kernel, it reaches 0.89 against 0.96 for
our shape field, with 3.2--3.7 times our gradient RMSE, bottleneck distance and
elevation RMSE. The smoothed SZ3 reconstruction reaches an F1 of 0.58, since SZ3
reaches a file of about 0.7\,KB only with an error bound of about a sixth of
the tile's elevation range. Our shape field is more accurate than each of these
fields on every metric and in every GSD group.

\subsection{Conversion time and model size}
\label{sec:exp-conversion}

\tabref{tab:conversion} reports the time to convert and decode a tile. For every
method, the times cover the networks on the GPU and exclude file output and
entropy coding, including the entropy coding on the CPU that per-tile step
selection uses to obtain the size of each candidate file. Feed-forward conversion takes 35\,ms per tile, eight times the 4.3\,ms of
HUVR. Encoding takes 3.2\,ms of this time, and per-tile step selection, which
quantizes and decodes the patch tokens at all 13 steps, takes the remaining
32\,ms. Decoding takes 4.1\,ms per tile for the full reconstruction and 2.1\,ms
for the shape field. As a reference for per-tile fitting, a
SIREN~\cite{sitzmann2020siren} with four sine layers of width 256 is fitted to
each of 100 validation tiles until it reaches the PSNR of our full
reconstruction of that tile at the finest configuration. Its network has
198,401 trainable parameters and is neither quantized nor coded, so that it
takes 397\,KB in 16-bit floating point, more than 50 times our largest files.
Per-tile fitting of this SIREN requires 18\,s per tile on average, and 9--23\,s across GSD groups, to reach the same accuracy, and its network would
still need quantization and entropy coding to become a file.
Feed-forward conversion is thus more than two orders of magnitude faster than
per-tile fitting.

\begin{table}[t]
\small
\caption{\textbf{Conversion and decoding time per tile.} GPU time per tile on one NVIDIA RTX A6000, and throughput in tiles converted per second. Our conversion is split into encoding and per-tile step selection. Functa's conversion includes its three gradient steps. Per-tile fitting optimizes a SIREN for each tile until it reaches the accuracy of our file at the finest configuration.}
\label{tab:conversion}
\setlength{\tabcolsep}{4pt}
\tablerules
\begin{tabular}{l I S[table-format=5.1, group-digits=none] S[table-format=3.2] I S[table-format=2.2] S[table-format=1.2]}
\toprule
 & \multicolumn{2}{c I}{Conversion} & \multicolumn{2}{c}{Decoding (ms)} \\
 & {Time (ms)} & {Tiles/s} & {Full} & {Shape field} \\
\midrule
Ours & 34.9 & 28.62 & 4.09 & 2.12 \\
\quad encoding & 3.2 & 309.10 & {---} & {---} \\
\quad per-tile step selection & 31.7 & {---} & {---} & {---} \\[3pt]
HUVR+SIREN & 4.3 & 233.40 & 5.06 & {---} \\
HUVR & 4.3 & 234.07 & 2.34 & {---} \\
TransINR & 10.8 & 92.65 & 3.44 & {---} \\
Functa & 260.8 & 3.83 & 44.19 & {---} \\
\midrule
Per-tile fitting & 18343.4 & 0.05 & {---} & {---} \\
\bottomrule
\end{tabular}
\end{table}

\begin{table}[t]
\small
\caption{\textbf{Size of each shared model.} Parameters and size (MB $=10^6$ bytes of 32-bit weights) of the encoders and of the decoding networks, the part needed to decode a neural terrain format file. Decoding our neural terrain format files also needs the context entropy models, 2.4\,MB. Functa has no encoder network and converts a tile by three gradient steps from a learned initialization of 512 values. The raster codecs need no shared model.}
\label{tab:model-size}
\tablerules
\begin{tabular}{l I S[table-format=<2.2, table-align-comparator=false] S[table-format=<3.1, table-align-comparator=false] I S[table-format=2.2] S[table-format=3.1] I S[table-format=3.2] S[table-format=3.1]}
\toprule
 & \multicolumn{2}{c I}{Encoder} & \multicolumn{2}{c I}{Decoding networks} & \multicolumn{2}{c}{Total} \\
 & {Param.\ (M)} & {MB} & {Param.\ (M)} & {MB} & {Param.\ (M)} & {MB} \\
\midrule
Ours & 21.28 & 85.1 & 3.42 & 13.7 & 24.70 & 98.8 \\[3pt]
HUVR+SIREN & 85.73 & 342.9 & 35.34 & 141.3 & 121.07 & 484.3 \\
HUVR & 85.73 & 342.9 & 34.42 & 137.7 & 120.16 & 480.6 \\
TransINR & 44.58 & 178.3 & 0.26 & 1.1 & 44.84 & 179.4 \\
Functa & <0.01 & <0.1 & 7.62 & 30.5 & 7.62 & 30.5 \\
\bottomrule
\end{tabular}
\end{table}

Post-training refinement is an optional step that trades conversion time for
accuracy. It also shows how close the feed-forward tokens are to the best tokens
that the shared networks can decode. On the validation tiles at the base
patch-token step $\stepp$, without per-tile step selection, refining the tokens
of a tile for about one second, after which the gain levels off, raises the
PSNR of the full reconstruction by only 0.4\,dB, from 51.0 to 51.4\,dB, while
the file grows by 1.3\%. The amortization gap of the full reconstruction is
therefore small, and its remaining error comes from the shared decoding networks
and the quantization step, not from the encoder. The gap is larger for the
shape field, whose elevation RMSE refinement nearly halves, from 0.28\,m to
0.15\,m.
\figref{fig:refinement} in the appendix shows both against refinement time.
All other results use feed-forward conversion.

Besides the files, a recipient needs the shared networks, which are obtained
once. \tabref{tab:model-size} compares the shared models. Our shared
model has 24.7 million parameters, a fifth of those of HUVR+SIREN, 121.1
million, and HUVR, 120.2 million. Decoding a neural terrain format file needs the
decoding networks (13.7\,MB) and the context entropy models (2.4\,MB),
16.1\,MB in all, against 141.3\,MB for the decoding networks of HUVR+SIREN.

\subsection{Robustness to no-data patches}
\label{sec:exp-nodata}

Since a no-data patch stores no token, a tile with missing areas is stored with
the tokens of its kept patches alone. \tabref{tab:masking} tests whether
masked training keeps these patches accurate. Masks turn 10\%, 25\% or 50\% of the patches of complete
test tiles into no-data patches, scattered or in blocks, so that the complete
tile gives the reference. At the base patch-token step $\stepp$, the PSNR of
the full reconstruction on the kept patches is compared with that of encoding
every patch. Our
method loses 0.02--0.21\,dB. The same model trained without masks, which keeps
every patch and reads the missing samples as a constant, loses 0.17--2.43\,dB,
most of it when the no-data patches are scattered, so that many regions hold
constant-filled patches. With masked training, missing areas therefore leave
the accuracy of the rest of the tile nearly unchanged.

\begin{table}[t]
\small
\caption{\textbf{Robustness to no-data patches.} Change in full-reconstruction PSNR (dB) on the kept patches when 10\%, 25\% or 50\% of a tile's patches are no-data patches, scattered or in blocks, for our method and for the same model trained without masks on constant-filled input. Tokens are quantized at the base patch-token step $\stepp$ and decoded with the deblocking filter, so the comparison is at equal step.}
\label{tab:masking}
\tablerules
\begin{tabular}{l I *{3}{S[table-format=-1.2]} I *{3}{S[table-format=-1.2]}}
\toprule
 & \multicolumn{3}{c I}{Ours} & \multicolumn{3}{c}{Trained without masks} \\
No-data patches & {10\%} & {25\%} & {50\%} & {10\%} & {25\%} & {50\%} \\
\midrule
Scattered patches & -0.03 & -0.09 & -0.21 & -0.37 & -0.93 & -2.43 \\
Blocks of patches & -0.02 & -0.03 & -0.04 & -0.17 & -0.26 & -0.43 \\
\bottomrule
\end{tabular}
\end{table}

\subsection{Joint decoding across tiles}
\label{sec:exp-seams}

Joint decoding is tested on the 229 pairs of adjoining tiles in the test split,
all in \grp{1} and \grp{2}, the only groups whose tiles adjoin. Each tile is
encoded alone, and its shape field is decoded jointly with its neighbors by
\eqnref{eq:joint} and, for comparison, independently from its own region
tokens. As a post-processing alternative to joint decoding, we also feather the
independently decoded fields, i.e., add a correction that removes the elevation
jump and fades out within 16 samples of the seam. At each seam, we measure the
elevation jump, i.e., the difference between the two one-sided limits of the
shape field on the seam line, and the elevation and gradient RMSE of the shape
field against the shape target of the whole pair within 16 samples of the seam.

Over the pairs, independent decoding leaves an elevation jump of 1.65\,m on average at the seam, and joint decoding, which
blends the edge regions of both tiles into one surface, leaves none by
construction. Within 16
samples of a seam, the elevation RMSE of the jointly decoded shape field is
0.12\,m against 0.41\,m for independent decoding, and its gradient RMSE
$21.5\times10^{-3}$ against $56.5\times10^{-3}$\,m/m. Feathering brings the
elevation RMSE to 0.14\,m, close to that of joint decoding, but leaves a
gradient RMSE of $42.4\times10^{-3}$\,m/m, twice that of joint decoding.
Joint decoding therefore turns the shape fields of adjoining tiles into one
continuous surface and reduces the elevation RMSE near the seams by about 70\%
relative to independent decoding.

\begin{figure}[!t]
  \centering
  \includegraphics[width=\textwidth]{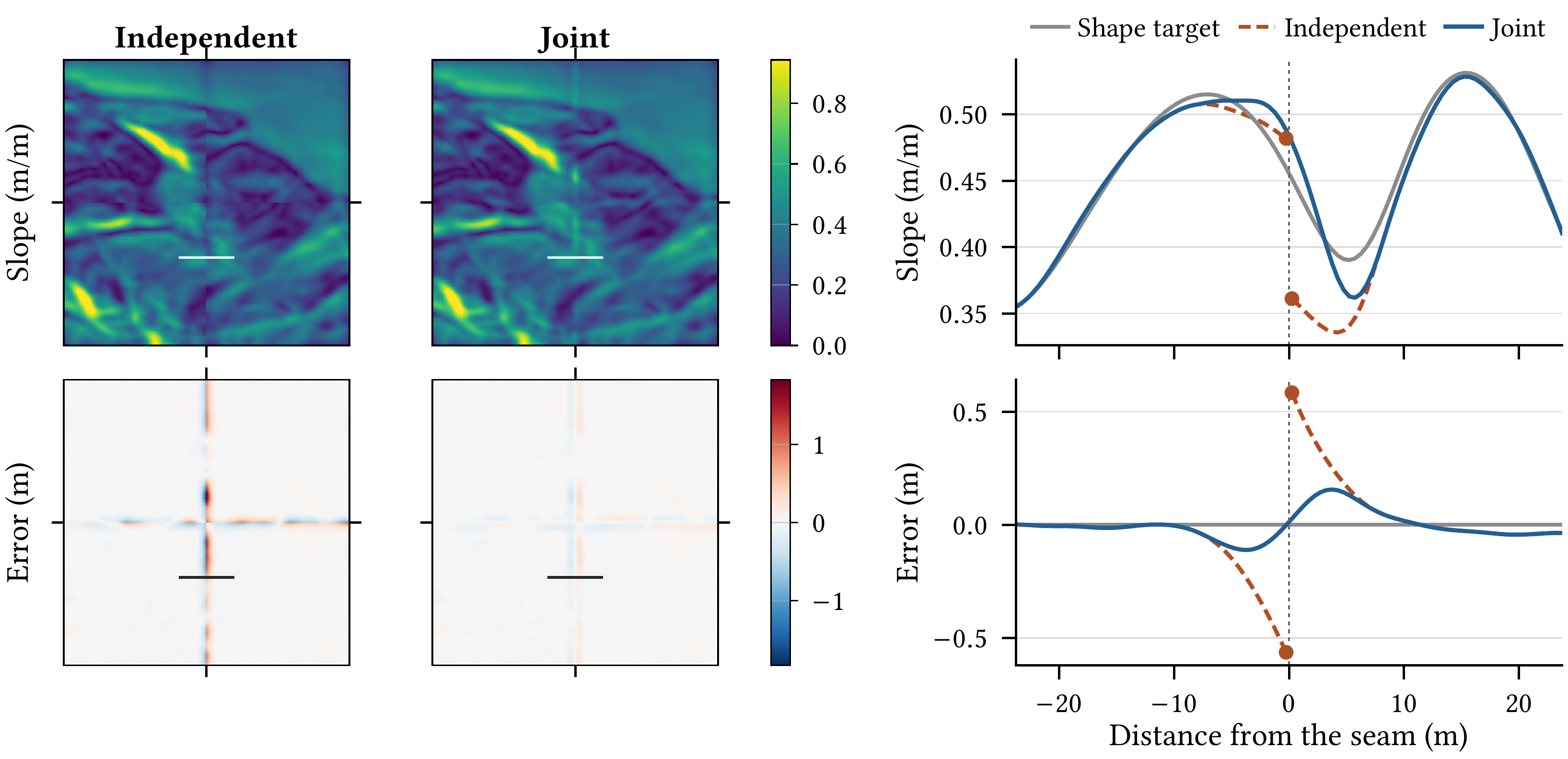}
  \caption{\textbf{Shape field across tile seams.} A $2\times2$ mosaic
  of swissALTI3D test tiles at 0.5\,m GSD (Federal Office of Topography
  swisstopo). The maps show slope magnitude from the analytic gradient
  and elevation error relative to the shape target. Frame ticks mark seams.
  The profiles follow the short horizontal segments. Dots mark the samples
  on either side of the jump under independent decoding. Joint decoding
  gives a continuous surface across the seam.}
  \Description{A cross of large elevation errors follows the seams
  under independent decoding. Joint decoding largely removes the cross.
  Across the vertical seam, the dashed slope and error curves jump while
  the solid blue curves vary smoothly.}
  \label{fig:seams}
\end{figure}

\figref{fig:seams} shows one of the 27 test mosaics of $2\times2$ adjoining
tiles, four swissALTI3D tiles of 0.5\,m GSD from the Federal Office of
Topography swisstopo. Decoded independently, the shape field breaks along the
seams in both its slope and its error. Decoded jointly, it is continuous, and in
this mosaic its elevation RMSE within 16 samples of the seams falls from
0.34\,m to 0.10\,m.

\begin{figure}[!t]
  \centering
  \includegraphics[width=\textwidth]{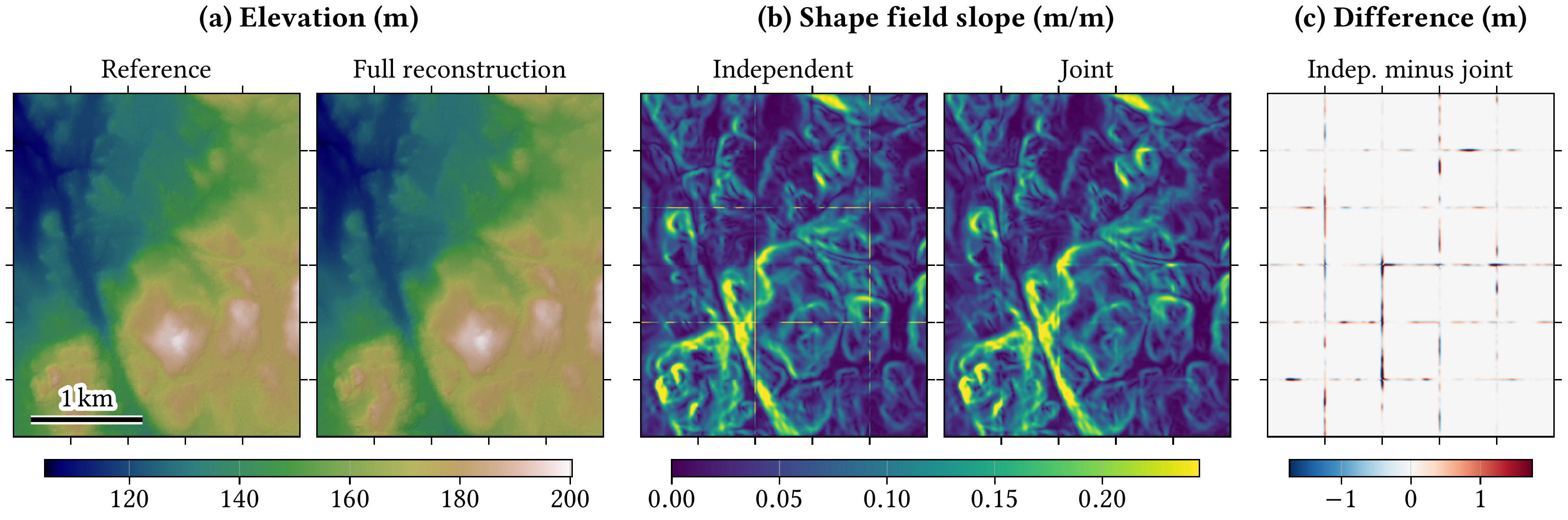}
  \caption{\textbf{Joint decoding over a large area.}
  (a) Reference and reconstructed elevations over $5\times6$ adjoining
  tiles outside the dataset (2.56 by 3.07\,km at 2\,m GSD).
  (b) Slope magnitude computed by finite differences reveals the seams
  under independent decoding. Frame ticks mark the seams.
  (c) The two shape fields differ in elevation only near the seams.
  Contains data from the National Land Survey of Finland Elevation model
  2\,m 11/2026 (CC BY 4.0), cropped to the area shown.}
  \Description{The reference and full reconstruction show similar shaded
  relief. Straight lines cross the independently decoded slope map and
  disappear under joint decoding. The final map shows independent minus
  joint elevation, with differences concentrated along the seams.}
  \label{fig:area}
\end{figure}

To illustrate joint decoding over a larger area, we convert 30 adjoining tiles
of the National Land Survey of Finland Elevation model 2\,m that cover
2.56\,km by 3.07\,km outside the dataset. Each tile is converted feed-forward
into its own neural terrain format file, and conversion of the whole area takes
about 1\,s of GPU time, measured as for \tabref{tab:conversion}. At the
finest configuration, the 30 files take 214\,KB against 7.9\,MB of 32-bit
elevations. \figref{fig:area} shows the full reconstruction of the area and its
shape field decoded jointly and independently. The jointly decoded shape field
is one surface across the 30 tiles, whereas independent decoding leaves lines
along the seams, which the difference panel shows.

\subsection{Ablation study}
\label{sec:exp-design}

\tabref{tab:ablations} reports ablations that remove or replace one design
choice at a time, and its last row also removes per-tile step selection and the
deblocking filter. Each is trained from scratch with the schedule of our method,
except for the two factorized rows, which recode the tokens of one of our
trained models. The appendix separates the gains of the deblocking filter and
per-tile step selection and reports a further ablation of the stop-gradient.

\begin{table}[t]
\footnotesize
\caption{\textbf{Ablation study.} Group-averaged full-reconstruction PSNR at the three matched file sizes and the shape field's elevation RMSE, gradient RMSE and critical-point F1 of our method and of five ablations, each of which removes ($-$) or replaces ($-$, $+$) one design choice. The last row also removes per-tile step selection and the deblocking filter from the row above it. The two factorized rows recode the tokens of one of the three trained models of our method, so their shape-field values are those of that model. The best value in each column is in bold, and \emph{n.r.}\ marks a matched file size that the ablation's files do not reach.}
\label{tab:ablations}
\setlength{\tabcolsep}{2.8pt}
\tablerules
\begin{tabular}{l I *{3}{S[table-format=2.1]} I S[table-format=1.3] I S[table-format=1.2] I S[table-format=1.3]}
\toprule
 & \multicolumn{3}{c I}{Full reconstruction} & \multicolumn{3}{c}{Shape field} \\
 & \multicolumn{3}{c I}{PSNR (dB) $\uparrow$} & {Elevation} & {Gradient} & {Critical-point} \\
 & {\num{2788}\,B} & {\num{4257}\,B} & {\num{6501}\,B} & {RMSE (m) $\downarrow$} & {RMSE $\downarrow$} & {F1 $\uparrow$} \\
 & & & & & {($10^{-3}$\,m/m)} & \\
\midrule
Ours & 45.4 & 49.8 & \bfseries 50.8 & \bfseries 0.291 & 2.31 & \bfseries 0.962 \\
\midrule
$-$ region self-attention & 45.2 & 49.8 & \bfseries 50.8 & 0.454 & 3.72 & 0.948 \\
$-$ boundary embedding, $+$ reflection & 45.2 & 49.8 & \bfseries 50.8 & 0.400 & 3.19 & 0.947 \\
$-$ residual encoding & 38.3 & 38.6 & {\emph{n.r.}} & 0.294 & \bfseries 2.29 & 0.961 \\
$-$ gradient matching term & \bfseries 45.8 & \bfseries 49.9 & \bfseries 50.8 & 0.559 & 7.22 & 0.924 \\
$-$ context entropy model, $+$ factorized & {\emph{n.r.}} & 47.2 & 50.6 & 0.301 & 2.31 & 0.960 \\
\quad $-$ step selection, $-$ deblocking & {\emph{n.r.}} & 46.3 & 50.0 & 0.301 & 2.31 & 0.960 \\
\bottomrule
\end{tabular}
\end{table}

Encoding the residual is the largest single contribution. When the geometry
encoder reads the tile instead of the residual against the decoded shape field,
it no longer sees the shape field, so that its tokens cannot encode what that
field misses. This error does not shrink with the quantization step, and the PSNR stays near 38.6\,dB, 11.2\,dB below ours at
4.3\,KB.

Region self-attention and the boundary embedding serve mainly the shape field,
since they give each region the content of its neighbors and the position of
the tile edge. They lower its elevation RMSE by 36\% and 27\% and raise its
critical-point F1 from about 0.95 to 0.962, whereas the full reconstruction
changes by at most 0.2\,dB, because the geometry field corrects what the shape
field misses.

The gradient matching term likewise improves the shape field at a small cost in
the full reconstruction. It reduces the gradient RMSE of the shape field by 68\%
and raises its critical-point F1 from 0.924 to 0.962, while the full
reconstruction loses at most 0.4\,dB. We keep the term because slope and
critical-point analysis read the shape field.

Finally, the coding of our tokens explains part of our lead over HUVR, but not
all of it. With the factorized entropy model of the baselines, every file grows,
and the PSNR at 4.3\,KB falls by 2.6\,dB. Coding every
tile at one step without the deblocking filter costs another 0.9\,dB. Of our
5.3\,dB lead over HUVR at this size, 2.6\,dB thus come from the context entropy
model, 0.9\,dB from per-tile step selection and the deblocking filter, and
1.8\,dB from the tokens and the networks that produce them. Even when coded as
the baselines are, our method stays 2.5\,dB above SZ3 at this size.

\section{Conclusion}
\label{sec:conclusion}

In this paper, we presented an amortized two-level INR that converts each DEM
tile, without per-tile optimization, into a compact neural terrain format file.
As our experiments show, prior amortized INRs, once their latents are written
into files, are not consistently more accurate than a raster codec, and their
files offer no part that serves coarse-scale analysis directly. Our method
addresses both shortcomings. At matched file sizes, its files give the most
accurate reconstruction among all compared methods, 3.5--6.0\,dB above the
error-bounded raster codec SZ3. The first part of each file, about 0.7\,KB,
decodes separately into a shape field that recovers the significant critical
points of the smoothed tile. Beyond complete single tiles, a file skips no-data
patches without filling them, and masked training keeps the remaining patches
accurate. Joint decoding turns the shape fields of adjoining tiles into one
continuous surface. Furthermore, feed-forward
conversion is more than two orders of magnitude faster than fitting a network to each tile.
As files grow, the accuracy of our method saturates. From 4.3 to 6.5\,KB per
tile, it gains only 1.0\,dB, and optimizing the tokens of a tile adds only
0.4\,dB, so that the remaining error lies in the shared decoding networks and
the quantization step rather than in the encoder. Raising the capacity of the
decoding networks, and running analyses such as drainage and
watershed delineation directly on jointly decoded shape fields, are directions
for future work.

\begin{acks}
This work has been partially supported by the US National Science
Foundation under grant numbers IIS-1910766 and IIS-2114451.
\end{acks}

\bibliographystyle{ACM-Reference-Format}
\bibliography{references}

\appendix
\section{Method details}
\label{supp:method}

This section gives the architecture, coding and training settings of the method
of \secref{sec:method}, with the same notation.

\subsection{Normalization and shape loss}
\label{supp:method-normalization}

The GSD of a tile enters neither the networks nor the context entropy models.
The Gaussian $G_\sigma$ of \eqnref{eq:target} is truncated at $3\sigma=24$
samples and renormalized, and the shape target is defined where
$G_\sigma*\valid>0$, which includes every valid sample. The difference in the
shape loss of \eqnref{eq:coarse-loss} is
$\partial_d e(\pos)=128\big(e(\pos+\boldsymbol{\delta}_d)-e(\pos-\boldsymbol{\delta}_d)\big)$,
where $\boldsymbol{\delta}_d$ is the unit step along axis $d$, which is the
central difference per tile width of 256 samples.

\subsection{Encoders}
\label{supp:method-encoders}

\paragraph{Patch embeddings.}
Both encoders start from a patch-embedding stack of the same form, with separate
weights. A per-patch linear projection maps the 256 samples of a patch to an
embedding of width 384. Six patch blocks follow, each with two pre-normalized
residual sub-layers,
\begin{equation*}
  \mathbf{e}\leftarrow\mathbf{e}+\mathrm{Lin}\big(\mathrm{LN}(\mathbf{e})\big),\qquad
  \mathbf{e}\leftarrow\mathbf{e}+\mathrm{SwiGLU}\big(\mathrm{LN}(\mathbf{e})\big),
\end{equation*}
where $\mathbf{e}$ is a patch embedding, $\mathrm{LN}$ is layer normalization and
$\mathrm{SwiGLU}(\mathbf{e})=U_3\,\mathrm{LN}\big(\mathrm{SiLU}(U_1\mathbf{e})\odot U_2\mathbf{e}\big)$,
the SwiGLU of \citet{shazeer2020glu} with the inner layer normalization of
EVA-02~\cite{fang2024eva02}, has hidden width 1,024. A final layer normalization
closes the stack.

\paragraph{Region features and region blocks.}
A patch belongs to a region when its center lies inside the region's support.
The feature of a region $k\in\Live$ is initialized as
$\mathbf{q}_k=\mathbf{q}_0+\mathrm{MLP}(\bar{\mathbf{e}}_k)$, where
$\bar{\mathbf{e}}_k$ is the mean embedding of the kept patches of its support,
$\mathbf{q}_0$ is a learned vector and the MLP has two layers of width 384 with
GELU. A region outside $\Live$ takes the boundary embedding. Each of the two
region blocks applies three pre-normalized residual sub-layers in order.
\begin{enumerate}
  \item Region-to-patch cross-attention, from the region feature to the
    embeddings of the kept patches in its support.
  \item Region self-attention over the $3\times3$ neighborhood of the region,
    the region itself included, in which positions beyond the tile edge and
    regions outside $\Live$ show the boundary embedding.
  \item A SwiGLU sub-layer with hidden width 1,024.
\end{enumerate}
A layer normalization and a linear projection to 64 dimensions give the region
tokens. The geometry encoder applies a layer normalization and a linear
projection to 32 dimensions to each patch embedding and has no region blocks.

\paragraph{Positions and initialization.}
Positions enter only inside attention, through two-dimensional axial rotary
position embeddings~\cite{su2024roformer} in the layout of
EVA-02~\cite{fang2024eva02}. They are measured in patches, from the center of
each patch and of each region's support. Queries and keys are rotated and values
are not, so attention depends on relative positions. The encoders follow the
initialization of EVA-02.

\subsection{Modulation generators and shared SIRENs}
\label{supp:method-decoding}

The linear head of each modulation generator gives the amplitudes
$\boldsymbol{\alpha}_\ell$ and phases $\boldsymbol{\varphi}_\ell$ of the three
modulated layers of \eqnref{eq:siren}. It starts with zero weights, amplitude
biases of one and phase biases of zero, so that every token starts at the
identity modulation and the shared SIREN starts as a plain SIREN, initialized as
in \citet{sitzmann2020siren}. The output layer of the shape SIREN starts at zero,
so the shape field is zero at initialization. The gradient of the shape field,
also of the jointly decoded one, is computed analytically by forward-mode
automatic differentiation.

\subsection{Context entropy models}
\label{supp:method-entropy}

\paragraph{Order and context.}
The four subsets of the token grid are decoded in the order (even, even), (odd,
odd), (even, odd), (odd, even) of row and column indices, and each of the eight
channel groups holds 8 components of a region token or 4 of a patch token. A
component is predicted from four inputs.
\begin{itemize}
  \item The values of the 8 neighboring tokens decoded in earlier passes, set
    to zero for a neighbor that is absent or not yet decoded, with flags that
    mark which neighbors are available.
  \item The earlier channel groups of the same token.
  \item A static context, which for region tokens is the region center in
    $[-1,1]^2$ and $\log\rng$, and for patch tokens is the patch center in
    $[-1,1]^2$, $\log\rng$ and the dequantized region tokens interpolated to the
    patch with the windows $\win_k$.
  \item The logarithm of the step multiplier $\log\mult$, which is zero for
    region tokens.
\end{itemize}
The inputs are standardized with statistics of the fitting set.

\paragraph{Network and distribution.}
The network is one MLP with two hidden layers of width 256 and ReLU activations,
whose weights are masked by channel group as in MADE~\cite{germain2015made}, so
that the outputs for a channel group depend on the other inputs and on the
earlier groups of the same token only. For each component the network predicts
the weights $\pi_c$, means $\nu_c$ and scales $\kappa_c$ of a mixture of three
discretized logistics~\cite{salimans2017pixelcnnpp}, which gives the
probability of an integer symbol $y$ as
\begin{equation*}
  P(y)=\sum_{c=1}^{3}\pi_c\Big[\varsigma\Big(\frac{y+\tfrac12-\nu_c}{\kappa_c}\Big)
  -\varsigma\Big(\frac{y-\tfrac12-\nu_c}{\kappa_c}\Big)\Big],
\end{equation*}
where $\varsigma$ is the logistic sigmoid. The rare symbols outside
$[-1024,1024)$ are coded through an escape symbol. The probabilities drive an
integer arithmetic coder~\cite{witten1987arithmetic}.

\paragraph{Fitting.}
Both models are fitted on the feed-forward tokens of 8,000 tiles spaced evenly
over the training split, without random masks, to minimize the estimated code
length. For the patch-token model, each tile draws one of the 13 multipliers in
every batch, so that a single model serves every step. We use
AdamW~\cite{loshchilov2019adamw} with learning rate $10^{-3}$ and batches of 16
tiles, for up to 120 epochs with early stopping on held-out geographic groups of
the fitting set.

\subsection{Layout of the neural terrain format}
\label{supp:method-layout}

\tabref{tab:supp-layout} lists the fields of a neural terrain format file in
order. The checksum also depends on the context entropy models and the step
grid, so a file is decoded only with the models that wrote it.

\begin{table}[t]
  \caption{\textbf{Fields of a neural terrain format file, in order.} The fields up to the end of
  the region-token stream decode alone to the shape field, and the patch-token
  stream adds the geometry field.}
  \label{tab:supp-layout}
  \small\tablerules
  \begin{tabular}{@{}p{0.34\textwidth} I p{0.14\textwidth} I p{0.46\textwidth}@{}}
    \toprule
    Field & Bytes & Content \\
    \midrule
    magic & 2 & file signature \\
    checksum & 4 & CRC32 from the flags to the end of the region-token stream \\
    flags & 1 & patch mask present, index of the patch-token step \\
    offset $\off$ & 8 & 64-bit float, meters \\
    range $\rng$ & 8 & 64-bit float, meters \\
    GSD & 4 & 32-bit float, meters \\
    patch mask & 32 or 0 & 256 bits, present when the tile has a no-data patch \\
    length of the region-token stream & 1 or 2 & LEB128 integer \\
    region-token stream & about 660 & arithmetic-coded region tokens \\
    patch-token stream & remainder & arithmetic-coded patch tokens \\
    \bottomrule
  \end{tabular}
\end{table}

\subsection{Per-tile step selection}
\label{supp:method-steps}

The multipliers are
$\mathcal{M}=\{1,1.25,1.5,2,2.5,3,4,6,8,12,16,24,32\}$, so the patch-token steps
range from 0.02 to 0.64. The PSNR in \eqnref{eq:step-selection} is
$20\log_{10}\big(\max(\rng,\rng_{\min,q})/\mathrm{RMSE}\big)$, where
$\rng$ is the elevation range of the valid samples of the tile,
$\rng_{\min,q}$ is the 5th percentile of the ranges of the training tiles in its
GSD group $q$, and the RMSE is computed in meters on the valid samples. There is
one configuration per multiplier $\mult$, whose trade-off $\ratew$ is the
smallest at which the group-averaged mean file size on the validation split is
at most that of coding every tile with step $\stepp\mult$.

\subsection{Training}
\label{supp:method-training}

\paragraph{Optimization.}
We use AdamW~\cite{loshchilov2019adamw} with weight decay 0.01 and a learning
rate that rises linearly to $6.25\times10^{-5}$ over the first 500 updates and
then follows a cosine decay to $10^{-7}$. The gradient norm is clipped at 1
separately for the shape model, formed by $\Enc{s}$, $\Gen{s}$ and $\Siren{s}$,
and for the geometry model, formed by $\Enc{g}$, $\Gen{g}$ and $\Siren{g}$.
Training runs in single precision, data-parallel on four NVIDIA RTX A5000 GPUs,
and takes about 3.8 hours.

\paragraph{Batches and random masks.}
The mosaic of a batch comes from one source and one geographic group and is
flipped and rotated as one $512\times512$ raster, so that its tiles stay
adjoining. In every batch, 16 of the 32 tiles receive a random mask, four tiles
with each of four shapes. A scattered patch mask turns 1 to 128 random patches
into no-data patches, and a block patch mask turns 1 to 128 patches that form a
rectangle into no-data patches. A square mask hides $114\times114$ samples, and
a stripe mask hides a band of 51 samples across the tile.

\section{Experimental details}
\label{supp:experiments}

This section gives the dataset, the settings of the compared methods, the metric
definitions and the per-group results of \secref{sec:experiments}.

\subsection{Dataset}
\label{supp:exp-dataset}

\paragraph{Sources.}
\tabref{tab:supp-sources} lists the 13 sources of the dataset. GEBCO has no test
tile, so the test split draws on 12 sources. Each source keeps its own vertical
datum.

\begin{table}[t]
  \caption{\textbf{Sources of the dataset.} GSD group, source and provider,
  nominal GSD, surface, coverage, and the number of validation and test tiles.
  Arc-second GSDs are given with their approximate north--south spacing in
  meters.}
  \label{tab:supp-sources}
  \footnotesize
  \setlength{\tabcolsep}{3pt}\tablerules
  \begin{tabular}{@{}l I >{\raggedright\arraybackslash}p{0.30\textwidth} I l I l I >{\raggedright\arraybackslash}p{0.22\textwidth} I r r@{}}
    \toprule
    GSD group & Source, provider & Nominal GSD & Surface & Coverage & Val. & Test \\
    \midrule
    \grp{1} & swissALTI3D~\cite{swissALTI3D}, swisstopo & 0.5\,m & land & Switzerland & 167 & 167 \\
     & AHN5 DTM~\cite{ahn}, Rijkswaterstaat and PDOK & 0.5\,m & land & Netherlands & 167 & 167 \\
     & USGS 3DEP 1\,m DEM~\cite{usgs3dep,stoker2022threedep} & 1\,m & land & United States, lidar projects & 167 & 167 \\[3pt]
    \grp{2} & National Land Survey of Finland Elevation model 2\,m~\cite{nls2m} & 2\,m & land & Finland & 167 & 167 \\
     & NED 1/9$''$~\cite{usgs3dep}, USGS & 1/9$''$ ($\approx$3.4\,m) & land & United States, lidar project areas & 167 & 167 \\
     & CUDEM 1/9$''$~\cite{amante2023cudem}, NOAA NCEI & 1/9$''$ ($\approx$3.4\,m) & land & US coasts, Hawaii, Puerto Rico & 167 & 167 \\[3pt]
    \grp{3} & USGS 3DEP 1/3$''$ DEM~\cite{usgs3dep} & 1/3$''$ ($\approx$10.3\,m) & land & United States & 400 & 400 \\
     & CUDEM 1/3$''$~\cite{amante2023cudem}, NOAA NCEI & 1/3$''$ ($\approx$10.3\,m) & seafloor & US coastal waters, Hawaii, Puerto Rico & 100 & 100 \\[3pt]
    \grp{4} & FABDEM v1.2~\cite{hawker2022fabdem}, University of Bristol & 1$''$ ($\approx$30.7\,m) & land & global land & 395 & 422 \\
     & GMRT v4~\cite{ryan2009gmrt}, Lamont-Doherty Earth Observatory & $\approx$1.44$''$ ($\approx$44\,m) & seafloor & NW and NE Atlantic, NE Pacific, Tasman Sea & 105 & 78 \\[3pt]
    \grp{5} & MERIT DEM~\cite{yamazaki2017merit} & 3$''$ ($\approx$92\,m) & land & global land & 479 & 492 \\
     & EMODnet Bathymetry DTM 2024~\cite{emodnet2024dtm}, EMODnet Bathymetry Consortium & 1/16$'$ ($\approx$116\,m) & seafloor & European seas & 21 & 8 \\[3pt]
    \grp{6} & GEBCO 2026 grid~\cite{gebco2026grid}, GEBCO Bathymetric Compilation Group & 15$''$ ($\approx$463\,m) & seafloor & global, measured cells & 2 & 0 \\
    \bottomrule
  \end{tabular}
\end{table}

\paragraph{Tiles.}
A tile holds $256\times256$ elevation samples in 32-bit floating point. Tiles of
metric sources are cropped from the native grid without resampling, and tiles of
arc-second sources, used between $60^\circ$\,S and $60^\circ$\,N, are warped to
a UTM grid by bilinear resampling. Candidate tiles are non-overlapping windows
of each source granule. A candidate is rejected when more than 2\% of its
samples are no-data, when it is nearly planar, when many of its samples are
filled or lie on synthetic flats, or when it shows artifacts such as upsampling,
terracing, striping or spikes. The no-data samples of an accepted tile are
filled by harmonic inpainting and recorded in a per-tile mask, and every metric
is computed on the valid samples only.

\paragraph{Selection and splits.}
Within a source and GSD group, tiles are selected by stratified sampling over
relief, spectral slope and landform class and spread within each stratum by
farthest-point sampling over terrain descriptors, with a cap on the share of any
$10^\circ\times10^\circ$ cell. The splits are drawn by geographic group, the
square cells of an equal-area grid (EPSG:6933) that are 25\,km wide for GSDs up
to 15\,m, 100\,km for 15--60\,m and 500\,km above 60\,m. Each geographic group
goes as a whole to the training, validation or test split, with probabilities
0.90, 0.05 and 0.05, and no tile footprint overlaps a tile of another split
within a GSD group or a source. \tabref{tab:dataset} gives the tile counts.

\paragraph{Adjoining tiles.}
Adjoining tiles exist in \grp{1} and \grp{2}. The training split holds
686 $2\times2$ mosaics with 1,789 tiles, the validation split 169 pairs and eight
$2\times2$ mosaics, and the test split 229 pairs and 27 $2\times2$ mosaics.

\subsection{Compared methods}
\label{supp:exp-baselines}

\paragraph{Amortized INRs.}
All four amortized INRs are trained on the training split for as long as our
method, 90,000 updates of 32 tiles or, for Functa, the same number of tiles in
batches of eight, with the settings of \tabref{tab:supp-baselines}. They read
the stored raster with its inpainted values and are scored on the valid samples.
TransINR runs with patches of 9 samples and a padding of 7 on each side, so that
its 900 tokens cover the tile. TransINR, HUVR and HUVR+SIREN are trained on four
NVIDIA RTX A5000 GPUs per run, and Functa on 16.

\begin{table}[t]
  \caption{\textbf{Settings of the amortized INRs.} Optimizer and schedule, batch,
  input, the latent that defines the file size, the scale mode of its quantization
  step chosen on the validation split, and the parameters of the shared model.}
  \label{tab:supp-baselines}
  \footnotesize
  \setlength{\tabcolsep}{3pt}\tablerules
  \begin{tabular}{@{}>{\raggedright\arraybackslash}p{0.13\textwidth} I >{\raggedright\arraybackslash}p{0.24\textwidth} I >{\raggedright\arraybackslash}p{0.19\textwidth} I >{\raggedright\arraybackslash}p{0.16\textwidth} I p{0.10\textwidth} I r@{}}
    \toprule
    Method & Optimization & Input and target & Latent & Step scale & Parameters \\
    \midrule
    TransINR & Adam, $10^{-4}$, no weight decay, $\times0.1$ after 80\% of training, batch 32 & tile in $[-1,1]$ repeated to three channels, target in $[0,1]$ & $257\times256=65{,}792$ values & per channel & 44,844,801 \\
    HUVR & AdamW, peak $6.25\times10^{-5}$, weight decay 0.01, 2.5\% warm-up, cosine to $10^{-7}$, gradient clipping at 1, batch 32 & as TransINR & $257\times32=8{,}224$ values & global & 120,156,048 \\
    HUVR+SIREN & as HUVR & tile in $[-1,1]$ with a learned $1\times1$ projection & $256\times32=8{,}192$ values & global & 121,071,207 \\
    Functa & width 512, 15 layers, three inner steps with learned rates, Adam $3\times10^{-6}$, gradient clipping at 1, effective batch 8 & tile normalized to $[0,1]$ & 512 values & global & 7,619,585 \\
    \bottomrule
  \end{tabular}
\end{table}

\paragraph{Coding of the latents.}
A latent is quantized after training with a uniform step, a multiplier times
either the standard deviation of each channel or one scale for the whole latent,
and the validation split selects the mode for each method. The multiplier is
swept from $2^{3}$ to $2^{-24}$ in half octaves. The quantized values are
arithmetic-coded with factorized tables, one per channel and kind of latent,
fitted on 8,000 training tiles.

\paragraph{Raster codecs.}
SZ3~\cite{liang2022sz3} 3.1.7 and ZFP~\cite{lindstrom2014zfp} 1.0.1 run through
hdf5plugin, and LERC runs through GDAL 3.10.3 with
Deflate~\cite{deutsch1996deflate}, the best of its coding options on the
validation split. All three compress the stored raster minus the tile's offset.
SZ3, LERC and ZFP in fixed-accuracy mode take an absolute error bound, a fraction
of the tile's elevation range swept from $2^{0}$ to $2^{-14}$ in half octaves,
and ZFP in fixed-rate mode is swept from 1/16 to 8 bits per value in quarter
octaves. A file is the compressed stream without its HDF5 or GeoTIFF container.

\paragraph{Fields at the bytes read of the shape field.}
The overview of a tile is the mean of the valid samples of each $8\times8$
block minus the tile's offset, and SZ3 codes it with an absolute error bound
of $2^{-3}$ to $2^{-10}$ of the tile's elevation range in half octaves. An
interpolating bicubic spline through the block centers gives the field over the
tile and its analytic gradient. SZ3 on the whole tile takes error bounds of
$2^{0}$ to $2^{-5.5}$ of the range in half octaves. The Gaussian kernel of the
shape target smooths the spline field or the decoded raster, and the gradient
of a smoothed field is computed by central differences. Each file is charged
the 27-byte header, and the metrics of each field are interpolated in
logarithmic file size to our bytes read in each GSD group. The error bounds and
the spline are fixed on the validation split.

\paragraph{File sizes.}
Every file is charged the 27-byte header of \tabref{tab:supp-layout}. Our files
also count the length of the region-token stream and, when the tile has a
no-data patch, the 32-byte patch mask. Every neural terrain format file is
written, read back and decoded, and the value of our method at a matched file
size is the mean over the three models. Our range of file sizes in each GSD
group, and with it the matched file sizes, is measured on the validation split,
and \tabref{tab:main-comparison-groups} lists the matched file sizes of each
group.

\subsection{Metrics}
\label{supp:exp-metrics}

\paragraph{Full reconstruction.}
All metrics are computed per tile on the valid samples, in meters, from each
method's own decoded raster. PSNR is
$20\log_{10}\big(\max(\rng,\rng_{\min,q})/\mathrm{RMSE}\big)$, with the floor
$\rng_{\min,q}$ of \appref{supp:method-steps}, which is 1.28, 11.7, 40.5, 74.7
and 148.0\,m for \grp{1} to \grp{5}. Gradient RMSE uses the samples whose four
neighbors are valid, with central differences converted to meters per meter by
the GSD.

\paragraph{Shape field.}
Elevation RMSE is computed on the valid samples where both fields are defined,
and gradient RMSE compares the analytic gradient of the shape field with the
central difference of the shape target. Pits come from the 0-dimensional
persistence pairs of the sublevel sets of a field and peaks from those of its
negative, with a pit or a peak at the birth cell of its pair and a saddle at
the death cell. Points closer than $2\sigma=16$ samples to the tile edge are
excluded, and the counts of the critical-point F1 are summed over pits, peaks and
saddles. The bottleneck distance is the larger of those of pits and of peaks.
Tiles whose shape target spans less than 1\,m have no topological metrics, which
leaves 438 of the 501 test tiles of \grp{1}. Bytes read are the header, the
patch mask when present, the length field and the region-token stream, 29 bytes
of overhead and 662 bytes of region tokens on average.

\paragraph{Tile seams.}
Each tile of a pair or mosaic is encoded alone. The elevation jump at a seam is
the difference between the two one-sided limits of the shape field on the seam
line, root-mean-squared over the seam samples, and is zero for joint decoding.
Elevation RMSE and gradient RMSE near a seam compare the shape field with the
shape target of the whole mosaic within 16 samples on either side of each
internal seam. Post-hoc feathering extrapolates each side linearly to the seam
line, takes the jump $J$ between the two values and, at a distance $\delta$ in
samples from the seam, adds $+\tfrac{J}{2}\,\eta(\delta/16)$ before the seam and
$-\tfrac{J}{2}\,\eta(\delta/16)$ after it, with the window $\eta$ of
\secref{sec:method-coarse}. Since $\eta$ has zero slope on the seam line,
feathering removes the elevation jump but not the discontinuity of the gradient.

\subsection{Timing}
\label{supp:exp-timing}

Timing runs on one NVIDIA RTX A6000 with PyTorch 2.14 in 32-bit floating point,
for all methods in one job, on 160 validation tiles, 32 per GSD group, in
batches of eight. Twenty warm-up calls are discarded, and times are means over
100 timed calls. Conversion time runs from the prepared tile on the GPU to the
integer symbols on the GPU. For our method it includes both encoders, the shape
field that the geometry encoder reads and the GPU part of per-tile step
selection, and for Functa the three inner steps. It excludes reading tiles,
writing files and entropy coding. The encoding time of
\secref{sec:exp-conversion} is measured alone in a separate run.

\subsection{Per-tile fitting}
\label{supp:exp-fitting}

The SIREN of per-tile fitting has $\omega_0=30$ and the standard SIREN
initialization~\cite{sitzmann2020siren}. It is fitted to the standardized tile
by full-batch MSE with Adam~\cite{kingma2014adam} at a learning rate of
$10^{-4}$, for at most 5,000 updates. Fitting stops at the first check, every 10
updates, at which the PSNR on the valid samples reaches that of the feed-forward
full reconstruction of the same tile by one of our three models at the finest
configuration. The 100 tiles are 20 validation tiles per GSD group. Of these, 96
reach the target, and the other four enter with their time for 5,000 updates,
about 52\,s.

\subsection{Additional ablations and refinement}
\label{supp:exp-ablations}

\paragraph{Ablations.}
Each trained ablation changes one setting of our method, is trained from scratch
for 90,000 updates of 32 tiles on four NVIDIA RTX A5000 GPUs, and is evaluated
with the deblocking filter, per-tile step selection and its own context entropy
models.
\begin{itemize}
  \item \emph{Without region self-attention.} The self-attention sub-layer is
    removed, and each region reads only the patches of its support.
  \item \emph{Reflected neighbors instead of the boundary embedding.} A position
    beyond the tile edge shows the region mirrored about that edge.
  \item \emph{Without stop-gradient.} The geometry loss reaches the shape model
    through the input of the geometry encoder and through the loss itself. This
    ablation reaches 45.27, 49.78 and 50.79\,dB at the three matched file sizes,
    against 45.37, 49.81 and 50.78\,dB for our method, and its shape field has an
    elevation RMSE of 0.296\,m, a gradient RMSE of $2.33\times10^{-3}$\,m/m and a
    critical-point F1 of 0.962. The stop-gradient thus costs no accuracy, and it
    keeps the shape model trained by its own target alone.
  \item \emph{Geometry encoder reads the tile, not the residual.} The geometry
    encoder reads the normalized tile, and the geometry model still produces the
    geometry field with the same loss.
  \item \emph{Without the gradient matching term.} $\gradw=0$.
  \item \emph{Factorized instead of context entropy model.} Per-channel
    factorized tables, fitted as for the baselines, replace the context entropy
    models of a trained model of ours.
  \item \emph{Trained without masks.} The model receives no random masks, keeps
    every patch and reads no-data and hidden samples as 0 in normalized
    elevation, also when \tabref{tab:masking} turns patches into no-data patches.
    These samples are left out of the losses.
\end{itemize}

\paragraph{Deblocking filter and per-tile step selection.}
On the validation split, with the context entropy models and averaged over the
three trained models, the deblocking filter raises the PSNR of the full reconstruction by 0.26\,dB at
the base patch-token step $\stepp$ and by 0.44\,dB at the coarsest step
$32\stepp$, and it lowers the gradient RMSE by 2\% and 8\% at these steps. At
the same mean file size, per-tile step selection raises the PSNR
over coding every tile with one step, both with the deblocking filter, by
0.12\,dB at about 6.3\,KB per tile, 0.58\,dB at 4.6\,KB and 0.91\,dB at 3.3\,KB.

\paragraph{Refinement.}
Refinement runs on all 2,504 validation tiles for 0 to 128 steps on each kind of
token, with separate AdamW optimizers for the region tokens and the patch tokens
at learning rates of $10^{-4}$ and $3\times10^{-3}$.

\begin{figure}[t]
  \centering
  \includegraphics[width=\textwidth]{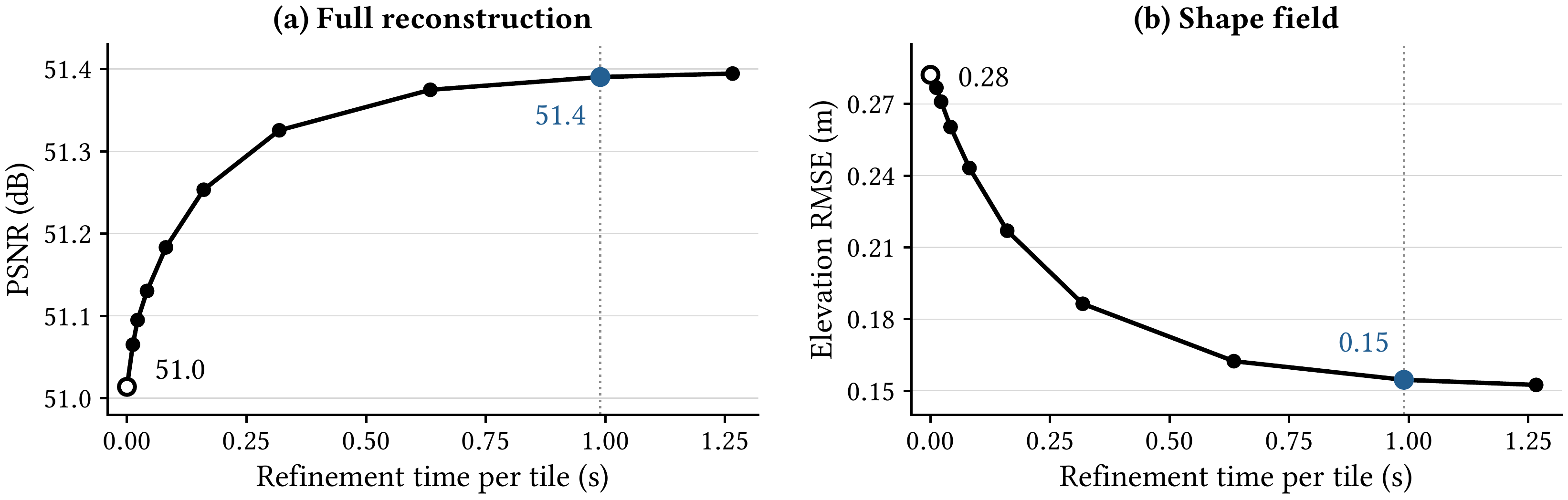}
  \caption{\textbf{Post-training refinement.}
  Starting from feed-forward conversion (open circles), about one second
  of refinement per tile (blue dots) raises full reconstruction PSNR by
  0.4\,dB and lowers the shape field's elevation RMSE by 45\%. Values are
  group averages over validation tiles at the base patch-token step.}
  \Description{PSNR rises from 51.0 to 51.4 decibels and the shape
  field's elevation RMSE falls from 0.28 to 0.15 meters. Both curves
  change most rapidly in the first fraction of a second and flatten by
  one second.}
  \label{fig:refinement}
\end{figure}

\subsection{Joint decoding over a large area}
\label{supp:exp-area}

The area is sheet N4321A of the National Land Survey of Finland Elevation model
2\,m, from laser scanning in 2021, centered at $62.08^\circ$\,N and
$25.22^\circ$\,E. Its $1{,}280\times1{,}536$ samples contain no no-data sample,
and no tile of the dataset overlaps the area. Conversion is timed as in
\appref{supp:exp-timing}.

\subsection{Results by GSD group}
\label{supp:exp-groups}

\begin{figure}[!hbp]
  \centering
  \includegraphics[width=\textwidth]{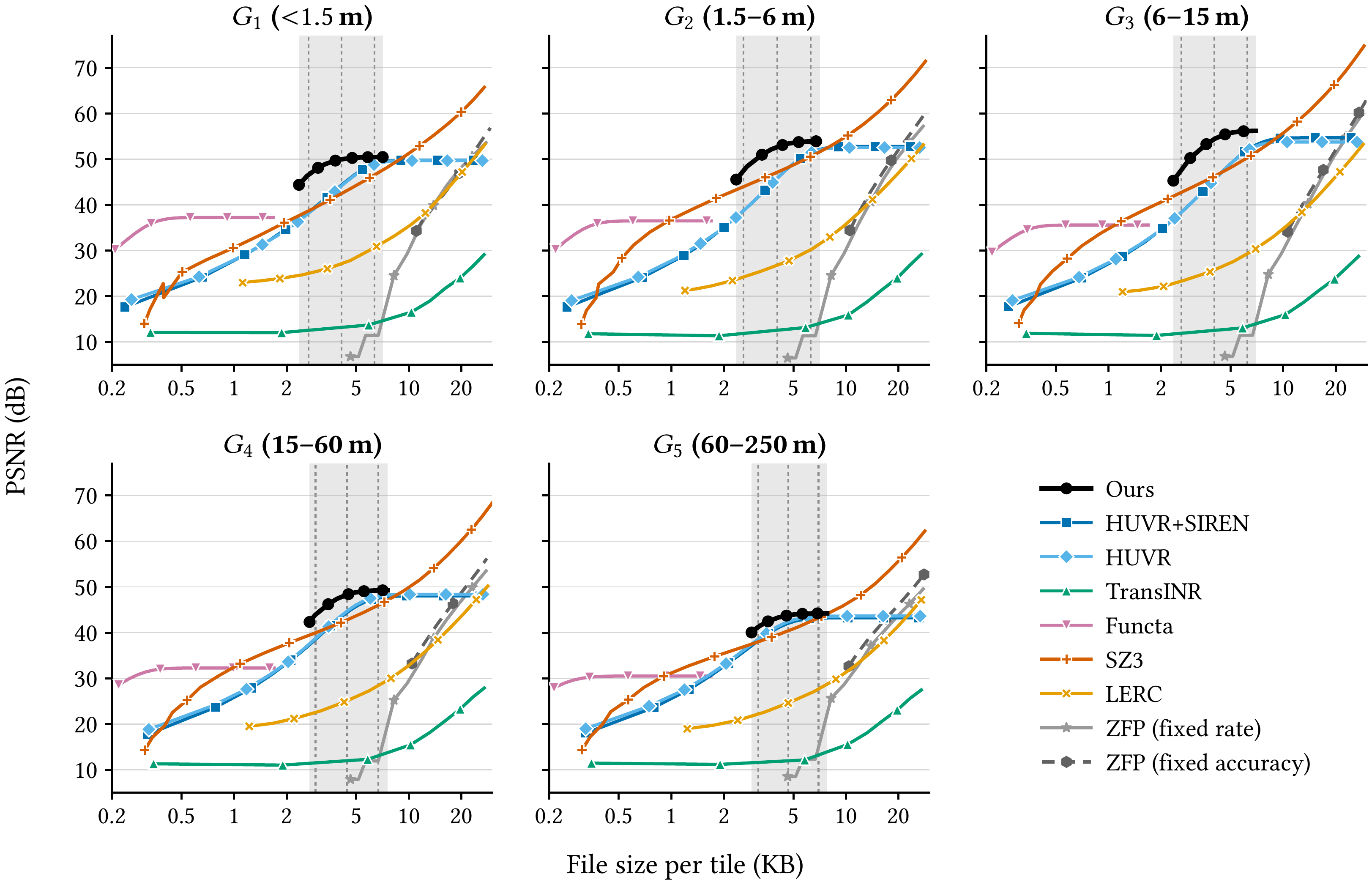}
  \caption{\textbf{File size--error curves by GSD group.} PSNR of the full
  reconstruction against file size per tile in each of the five GSD groups, with
  shared axes and a logarithmic file size scale. Both ZFP modes are included.
  In each panel, the gray band marks our range of file sizes in that
  group and the dotted lines mark the group's three matched file sizes.}
  \Description{Five line plots in two rows, one per GSD group, with the legend in
  the sixth cell. Each plots PSNR in decibels against file size per tile on a
  logarithmic axis for every method, including ZFP in fixed-rate and
  fixed-accuracy mode. In every panel our curve, drawn in black over a gray band,
  is the highest curve inside the band.}
  \label{fig:size-error-groups}
\end{figure}

\tabref{tab:main-comparison-groups} gives the PSNR of every method at the
matched file sizes of each GSD group, and \figref{fig:size-error-groups} the
file size--error curves. At the middle matched file size, the lead of our
method over both SZ3 and HUVR is smallest in \grp{5} and largest in \grp{3}.

\begin{table}[tbp]
\footnotesize
\caption{\textbf{Full-reconstruction PSNR (dB) by GSD group at the matched file sizes.} Each GSD group has its own three matched file sizes, and the group-averaged rows are the means over the five groups. The best value in each row is in bold. ZFP is in fixed-rate mode, and \emph{n.r.} marks a matched file size it does not reach. Functa and ZFP in fixed-accuracy mode have no column because their files reach none of the matched file sizes.}
\label{tab:main-comparison-groups}
\tablerules
\begin{tabular}{l I S[table-format=4.0] I S[table-format=2.1] I S[table-format=2.1] S[table-format=2.1] S[table-format=2.1] I S[table-format=2.1] S[table-format=2.1] S[table-format=2.1]}
\toprule
GSD group & {File size (B)} & {Ours} & {HUVR+SIREN} & {HUVR} & {TransINR} & {SZ3} & {LERC} & {ZFP (fixed rate)} \\
\midrule
\multirow{3}{*}{\grp{1} (${<}1.5$\,m)} & 2671 & \bfseries 46.6 & 38.4 & 38.2 & 12.6 & 38.7 & 25.0 & {\emph{n.r.}} \\
 & 4120 & \bfseries 50.0 & 44.3 & 44.2 & 13.2 & 42.5 & 27.1 & {\emph{n.r.}} \\
 & 6354 & \bfseries 50.4 & 48.9 & 48.8 & 14.1 & 46.5 & 30.6 & 11.4 \\[3pt]
\multirow{3}{*}{\grp{2} (1.5--6\,m)} & 2594 & \bfseries 47.5 & 38.7 & 38.7 & 11.9 & 44.0 & 24.2 & {\emph{n.r.}} \\
 & 4036 & \bfseries 52.6 & 45.8 & 45.8 & 12.6 & 47.1 & 26.8 & {\emph{n.r.}} \\
 & 6279 & \bfseries 53.9 & 51.4 & 51.4 & 13.5 & 50.5 & 30.2 & 11.3 \\[3pt]
\multirow{3}{*}{\grp{3} (6--15\,m)} & 2611 & \bfseries 47.6 & 38.4 & 38.4 & 11.9 & 42.7 & 23.3 & {\emph{n.r.}} \\
 & 4031 & \bfseries 54.4 & 45.5 & 45.5 & 12.5 & 46.2 & 25.7 & {\emph{n.r.}} \\
 & 6221 & \bfseries 56.1 & 51.9 & 51.8 & 13.4 & 50.3 & 29.3 & 11.5 \\[3pt]
\multirow{3}{*}{\grp{4} (15--60\,m)} & 2924 & \bfseries 43.9 & 38.5 & 38.7 & 11.5 & 40.0 & 22.5 & {\emph{n.r.}} \\
 & 4423 & \bfseries 48.3 & 44.4 & 44.7 & 12.0 & 42.8 & 25.1 & {\emph{n.r.}} \\
 & 6690 & \bfseries 49.2 & 47.6 & 47.9 & 13.1 & 46.0 & 28.4 & 12.0 \\[3pt]
\multirow{3}{*}{\grp{5} (60--250\,m)} & 3140 & \bfseries 41.2 & 38.2 & 38.5 & 11.6 & 38.0 & 22.2 & {\emph{n.r.}} \\
 & 4675 & \bfseries 43.8 & 42.1 & 42.4 & 12.0 & 40.4 & 24.6 & 8.5 \\
 & 6962 & \bfseries 44.2 & 43.2 & 43.5 & 13.2 & 43.2 & 27.7 & 15.0 \\
\midrule
\multirow{3}{*}{Group-averaged} & 2788 & \bfseries 45.4 & 38.4 & 38.5 & 11.9 & 40.7 & 23.4 & {\emph{n.r.}} \\
 & 4257 & \bfseries 49.8 & 44.4 & 44.5 & 12.4 & 43.8 & 25.9 & {\emph{n.r.}} \\
 & 6501 & \bfseries 50.8 & 48.6 & 48.7 & 13.4 & 47.3 & 29.2 & 12.2 \\
\bottomrule
\end{tabular}
\end{table}

\end{document}